\documentclass{amsart}
\usepackage[margin=1.05in]{geometry}
\usepackage{amsmath,amsthm,amssymb,mathtools}
\usepackage{microtype}
\usepackage{graphicx}
\usepackage{pgfplots}
\pgfplotsset{compat=1.18}
\usepgfplotslibrary{groupplots}
\usepackage[hidelinks]{hyperref}
\newtheorem{theorem}{Theorem}[section]
\theoremstyle{definition}
\newtheorem{definition}[theorem]{Definition}
\newtheorem{example}[theorem]{Example}
\theoremstyle{remark}

\newcommand{\R}{\mathbb R}

\newcommand{\Nzero}{\mathbb N_0}
\newcommand{\softmax}{\operatorname{softmax}}
\newcommand{\diag}{\operatorname{diag}}
\newcommand{\Lip}{\operatorname{Lip}}

\newcommand{\E}{\mathbb E}

\numberwithin{equation}{section}

\title[Graded Sigma--Pi layers]{Graded Sigma--Pi Layers:\\ Optimal Width and Sharp Quadratic Approximation}
\author[U. Fatima]{Ubaida Fatima}
\address{Department of Mathematics, NED University of Engineering \& Technology, University Road, Karachi 75270, Pakistan}
\email{ubaida@neduet.edu.pk}
\author[T. Shaska]{Tanush Shaska}
\address{Department of Computer Science, Oakland University, Rochester, MI, 48126}
\date{December 30, 2026}

\begin{document}
\begin{abstract}
We study real weighted-homogeneous quadratic Sigma--Pi layers and
prove that requiring the factors to respect the grading does not
change the minimum exact product width. At every prescribed width,
the best graded approximation has squared Frobenius error at most
twice the unrestricted optimum, and the constant two is sharp. The
optimal graded approximation is constructed explicitly from the
singular values of the blocks that pair complementary grades and the
eigenvalues of the midpoint block. Applied to the quadratic residuals
of a continuous transformer block over $\R$, it preserves equivariance
under weighted dilations and token permutations and gives an explicit
output-error bound. For layers of higher order we give a pruning bound
that is invariant under rescaling of the factors. Experiments on
algebraic targets separate the effects of the grading, of exact
scaling, and of low product width. On measured pressure drops in
two-phase flow, a graded layer has larger error than both neural
baselines within known fluid systems but smaller error than the
parameter-matched ordinary MLP on each of five held-out systems.
The comparison with the scaling-aware baseline is not conclusive.
\end{abstract}
\maketitle

\section{Introduction}\label{sec:intro}

Graded neural networks \cite{sh-89} and graded transformers
\cite{sh-95} are neural architectures over graded vector spaces.
Each coordinate carries a grade, and the grades determine which
features may interact and how each output scales. This paper studies
the polynomial layers of such architectures over $\R$, written as sums
of products of linear forms, that is, as Sigma--Pi layers.

Let $x_1,\ldots,x_d$ be real variables with positive integer grades
$q_1,\ldots,q_d$. A quadratic form $x^{\mathsf T}Ax$ over $\R$ is
weighted-homogeneous of degree $D$ when $A_{ij}=0$ unless
$q_i+q_j=D$. Such a form is a sum of products of real linear forms, and
the least number of products is its width. In a graded layer each
linear form may use coordinates of one grade only, and the two grades
in a product must add up to $D$. We ask what this restriction costs.

For exact representation it costs nothing: the least width is the same
with and without the restriction. For approximation at a smaller width
it can cost something, because a product that pairs two different grades
contributes a positive and a negative eigenvalue together, while an
unrestricted approximation may choose the two signs independently. We
determine the best graded approximation at every width and show that
its squared Frobenius error is at most twice the unrestricted optimum.
A form in three variables shows that the factor two cannot be improved.

We then use the best graded approximation to compress the quadratic
part of a transformer block that commutes with weighted dilations and
with permutations of the tokens. The compressed block keeps both
symmetries, and its output error is bounded explicitly. For layers of
higher order we bound the error made by removing coordinates, and we
combine this bound with a standard sample-size estimate for a fixed
feature map.

Products of affine forms appear in ridge polynomial networks
\cite{shin1995}, and Sigma--Pi networks with nonlinear activations in
\cite{luo2000}. Low-rank interaction models are studied in
\cite{blondel2016,chrysos2020}. The width of a form is the real
analogue of its Chow rank, which Torrance \cite{torrance2017} studies
for generic forms over an algebraically closed field. The formula for
the unrestricted width and the spectral tools are classical
\cite{hornjohnson2013}; related problems of structured and multilevel
low-rank approximation are treated in \cite{markovsky2008,parshakova2023}.
Equivariant attention is developed in \cite{hutchinson2021}, and
polynomial networks equivariant under symmetries of the parameters in
\cite{vo2025}. Our normalization is a weighted form of the one in
\cite{herbreteau2023,saied2026}. The approximation theorem for
transformers in \cite{yun2020} does not apply to the restricted block
considered here.

The experiments use algebraic targets with known grades and 1170
measured pressure drops in air--liquid flow. On the algebraic targets
the correct grading and a correct low width reduce the error, and
incorrect ones increase it. On the pressure data the graded layer is
less accurate than neural networks within known fluid systems, and more
accurate than an ordinary network of the same size on each of the five
held-out systems. The comparison with a network that has the same
scaling law is not conclusive. The experiments concern single layers,
not complete transformers.

\section{Graded polynomial layers}\label{sec:grading}

We use the graded vector-space architecture introduced in
\cite{sh-89} and extended to transformers in
\cite{sh-95}. The Sigma--Pi layers below implement
polynomial interactions with prescribed output grades through
explicit restrictions on factor supports.

All coefficients and variables are real; feature, token, and head
dimensions are positive integers. Matrix norms
$\|\cdot\|_2$ and $\|\cdot\|_F$ denote spectral and Frobenius
norms. Fix positive integer grades $\mathbf q=(q_1,\ldots,q_d)$.
On the ordinary vector space
\[
 V=\bigoplus_{\gamma\in\Gamma}V_\gamma,\qquad
 V_\gamma=\operatorname{span}\{e_i:q_i=\gamma\},\qquad
 d_\gamma=\dim V_\gamma,
\]
where $\Gamma$ is the set of occurring grades, introduce
\begin{equation}\label{eq:dilation}
 \delta_t x=(t^{q_1}x_1,\ldots,t^{q_d}x_d),\qquad t>0.
\end{equation}
Positive rational grades reduce to this convention after clearing
denominators and reparameterizing $t$.

\begin{definition}
A polynomial $P$ has weighted degree $D$ if every nonzero
monomial $x^\alpha$ in it satisfies $\mathbf q\cdot\alpha=D$.
Equivalently, $P(\delta_t x)=t^DP(x)$ for all $t>0$.
The zero polynomial is admissible at any specified degree.
A polynomial vector map respects given output grades when each
component has the corresponding weighted degree.
\end{definition}
The equivalence follows by grouping equal powers of $t$.
Ordinary and weighted degree can differ: for weights $(1,2)$,
$x_1^4$, $x_1^2x_2$, and $x_2^2$ all have weighted degree four.

\begin{definition}
For $z\in\R^s$, a scalar layer of width $R$ and order $m$ is
\begin{equation}\label{eq:layer}
 f_\theta(z)=c+\sum_{r=1}^{R}a_r\prod_{k=1}^{m}
                  (b_{rk}+w_{rk}^{\mathsf T}z).
\end{equation}
For $R,m\geq1$ its dense stored parameter count is
\begin{equation}\label{eq:params}
 P=1+R+Rm(s+1).
\end{equation}
A shared $p$-output layer has $Rm(s+1)+p(R+1)$ parameters.
These are storage counts, because factor rescalings may leave
the function unchanged. Empty sums are allowed for width zero.
\end{definition}
We use \emph{Sigma--Pi} for the outer sum of products. Each
product of affine sums is a pi--sigma unit in the terminology
of \cite{shin1995}. For ordinary homogeneous quadratics, $m=2$,
the factors are bias-free, $c=0$, and outer coefficients may be
absorbed into factors.

Write $\ell_{rk}(z)=b_{rk}+w_{rk}^{\mathsf T}z$ for each factor.

\subsection{Homogeneous factor supports}\label{sec:factors}
Assign weight $\widetilde q_i$ to $z_i$. Suppose each nonconstant
factor $\ell_{rk}$ is bias-free and supported only on coordinates
of one weight $\gamma_{rk}$; allow constant factors with
$\gamma_{rk}=0$. If
$\sum_k\gamma_{rk}=D$ for every active $r$, and $c=0$ when $D>0$,
then $f_\theta$ is weighted-homogeneous of degree $D$.

Each factor transforms by $t^{\gamma_{rk}}$. Its product transforms
by $t^D$, and so does their sum.
These are sufficient architectural restrictions. Cancellations can
make other parameter choices homogeneous, but an unrestricted dense
factor does not provide a homogeneity guarantee.

In $\R[z_1,\ldots,z_s]$ with positive integer weights, a nonzero
product of nonzero polynomials is weighted-homogeneous if and only
if every factor is weighted-homogeneous. In particular, a nonzero
product of affine forms is weighted-homogeneous precisely when each
factor is either a nonzero constant or a bias-free linear form
supported on coordinates of one weight.

For a nonzero polynomial $g$, let $d_-(g)$ and $d_+(g)$ be its
smallest and largest occurring weighted degrees. The lowest-degree
component of $gh$ is the product of the lowest-degree components of
$g$ and $h$; this product is nonzero because the polynomial ring is
an integral domain. The same holds for the highest-degree components.
Consequently $d_\pm(gh)=d_\pm(g)+d_\pm(h)$.
The nonnegative spread $d_+-d_-$ of a product is the sum of the
spreads of its factors. It vanishes exactly when every spread
vanishes. An affine polynomial can have just one weighted degree
only in the two ways stated, since all variable weights are positive.
The nonzero-product condition is essential. The conclusion also
does not apply term by term to an arbitrary homogeneous sum: terms
of unwanted degree can cancel between different products.

\subsection{Gates and masks}
A diagonal gate $G=\diag(s_1,\ldots,s_d)$ is a numerical
coordinate scaling. In pruning statements $0\leq s_i\leq1$.
A mask $M_S=\diag(\mathbf1_{\{i\in S\}})$ sets discarded
coordinates to zero; $P_Sz=(z_i)_{i\in S}$ denotes the retained
vector. The retained dimension is $s=|S|$.
Both maps commute with every dilation. Input masking therefore
preserves weighted homogeneity, possibly producing zero.

For fixed width and order and unrestricted real coefficients,
$\{x\mapsto f_\theta(Gx)\}=\{x\mapsto f_\theta(x)\}$
whenever $G$ is invertible.

Absorb $G$ into every factor by
$w_{rk}\mapsto G^{\mathsf T}w_{rk}$, and use $G^{-1}$ for
the reverse inclusion.
A nonzero gate alone therefore does not reduce the hypothesis
class. Coefficient constraints or actual coordinate removal
can do so. If powers $z_i=s_ix_i^{p_i}$ are used instead,
the induced grade is $p_iq_i$; even powers may lose sign
information. Such a feature transformation is separate from gating.

\subsection{Representation and dimension bounds}\label{sec:representation}
The following standard bounds locate the width constraint within
general polynomial representation. They also identify the full
coefficient spaces used as baselines in
Section~\ref{sec:coefficientlearning}. They also explain why the exact
quadratic results in Section~\ref{sec:quadratic} require more than
a parameter count. The dimension argument is the affine version
of the usual Chow parameter count \cite{torrance2017}.

A sum of $R$ products of $m$ homogeneous linear forms has
$R(ms+1)$ stored coefficients in its bias-free parameterization.
Expanding a homogeneous polynomial of ordinary degree $m$ in
its $\binom{s+m-1}{m}$ monomials gives a representation with
$R\leq\binom{s+m-1}{m}$: each monomial is a product of $m$
coordinate forms, and its coefficient is absorbed into $a_r$.
For a polynomial of degree at most $m$, pad shorter products
with the constant factor $1$. The same argument gives
$R\leq\binom{s+m}{m}$ in \eqref{eq:layer}; the separate constant
$c$ can reduce this count by one.

Let $N=\binom{s+m-1}{m}$. If $R[m(s-1)+1]<N$, the degree-$m$ homogeneous
polynomials representable by $R$ products of $m$ real linear forms form
a set of Lebesgue measure zero in the $N$-dimensional coefficient space.
Thus almost every such polynomial requires
\[
 R\geq\left\lceil\frac{N}{m(s-1)+1}\right\rceil.
\]

In each nonzero linear factor choose a nonzero coefficient, divide
the factor by that coefficient, and absorb the coefficient into the
outer scalar $a_r$. The normalized factor has $s-1$ free coefficients.
For each product this leaves $m(s-1)+1$ parameters, including $a_r$.
There are only finitely many choices of pivot coordinates. Zero
summands are included by setting their outer scalar to zero.
Expansion on each resulting chart is a polynomial map from
$\R^{R[m(s-1)+1]}$ to $\R^N$.
On each bounded parameter cube it is Lipschitz. A Lipschitz image of a
bounded subset of $\R^a$ in $\R^N$, with $a<N$, has zero $N$-dimensional
Lebesgue measure: covering the domain by $O(\eta^{-a})$ cubes of side
$\eta$ covers its image by sets of diameter $O(\eta)$, with total
$N$-dimensional volume $O(\eta^{N-a})$. Let $\eta$ tend to zero, then
take the countable union over parameter cubes of increasing size and
the finite union over pivot charts.
This lower bound is not a sharp formula for minimal width, but it
already excludes an $O(sm)$ representation for arbitrary homogeneous
polynomials as $s$ and $m$ grow. The binomial coefficient is polynomial
in $s$ for fixed $m$ and in $m$ for fixed $s$, but not jointly polynomial
in both.

For positive integer weights define
\[
 N_{\mathbf q}(D)=\#\{\alpha\in\Nzero^d:\mathbf q\cdot\alpha=D\}.
\]
The monomial construction above represents
every nonzero weighted-homogeneous polynomial of degree $D>0$ with
$R\leq N_{\mathbf q}(D)$ and
$m=\max\{1,\lfloor D/q_{\min}\rfloor\}$, padding by constants as needed.
Every product satisfies the factor-support conditions in
Section~\ref{sec:factors}. The counts
have the formal generating function
\begin{equation}\label{eq:hilbert}
 \sum_{D\geq0}N_{\mathbf q}(D)t^D
 =\prod_{i=1}^{d}\frac{1}{1-t^{q_i}},
\end{equation}
obtained by multiplying the geometric series for the exponents of each
variable. For weights $(1,2)$, the degree-four space has basis
$x_1^4,x_1^2x_2,x_2^2$. Its dimension is three, whereas the full ordinary
degree-at-most-four space in two variables has dimension fifteen.
This reduction comes from restricting the admissible monomials.

There is a corresponding dimension obstruction when factors are
required to respect the grading. Let $\Gamma$ be the set of occurring
positive weights and $d_\gamma=\dim V_\gamma$. For $D>0$, define
\begin{align*}
 N_{\mathbf q}(D,m)
 &=\#\{\alpha:\mathbf q\cdot\alpha=D,\ |\alpha|\leq m\},\\
 \mathcal K(D,m)
 &=\left\{\kappa\in\Nzero^{\Gamma}:
       \sum_{\gamma\in\Gamma}\gamma\kappa_\gamma=D,
       \ \sum_{\gamma\in\Gamma}\kappa_\gamma\leq m\right\}.
\end{align*}
Here $\kappa_\gamma$ counts factors of weight $\gamma$; unused
positions are padded by constants. Assume $\mathcal K(D,m)$ is
nonempty and put
\[
 p_* =\max_{\kappa\in\mathcal K(D,m)}
       \left[1+\sum_{\gamma\in\Gamma}
                        \kappa_\gamma(d_\gamma-1)\right].
\]

If $Rp_*<N_{\mathbf q}(D,m)$, the weighted-homogeneous polynomials
of degree $D$ and ordinary degree at most $m$ that admit $R$
grade-compatible product terms form a set of Lebesgue measure zero
in their coefficient space.

For a fixed profile $\kappa$, normalize one pivot coefficient in each
nonconstant factor as in the preceding dimension count.
A weight-$\gamma$ factor has $d_\gamma-1$ remaining parameters;
constant factors are absorbed into the outer scalar. A product
therefore has $1+\sum_\gamma\kappa_\gamma(d_\gamma-1)$ parameters.
There are finitely many profiles and pivot choices. Each width-$R$
chart has dimension at most $Rp_*$, so the same measure-zero
argument applies.
This statement concerns termwise homogeneous factorizations.
It makes no dimension claim for unrestricted products whose
nonhomogeneous components cancel in the final sum.

\subsection{Evaluation and differentiation}
For $n$ feature vectors, the shared $p$-output layer costs
\[
 O\bigl(nRm(s+1)+npR\bigr)
\]
arithmetic operations. No monomial expansion is required.
For a fixed product, let $v_k=\ell_{rk}(z)$ and compute
\[
 u_0=1,\quad u_k=u_{k-1}v_k,\qquad
 t_{m+1}=1,\quad t_k=v_kt_{k+1}.
\]
Then $h_r=u_m$ and
$\partial h_r/\partial v_k=u_{k-1}t_{k+1}$.
This computes all product derivatives in $O(m)$ operations without
division, including when some factors vanish. Learning the factorization
remains a nonconvex problem; efficient evaluation is not an optimization
guarantee.

For $u,v\in\R^m$ of grades one and three, the quadratic
$u^{\mathsf T}Cv$ has $m^2$ admissible coefficients. If $C$ has
rank $r$, its product representation stores $2mr$ factor entries
and evaluates in $O(mr)$ arithmetic operations per input.
This standard matrix-factorization saving is the mechanism tested
in the growing-dimensional experiment. It concerns the stored
predictor; it does not guarantee a smaller training workspace
or that the required factors can be learned efficiently.

\section{Exact width of graded quadratics}
\label{sec:quadratic}

Quadratics admit sharper conclusions than the general dimension
count. Throughout this section the factors are homogeneous linear
forms over $\R$, and the target has ordinary degree two. A target
may additionally be homogeneous for a nontrivial weighted grading.
All matrix approximation statements use the fixed Euclidean
coordinates specified below.

\subsection{Product width and inertia}
Write $P_A(x)=x^{\mathsf T}Ax$ for a real symmetric $d\times d$
matrix $A$. Its product width is
\[
 \rho(A)=\min\left\{R:
      P_A(x)=\sum_{r=1}^{R}L_r(x)M_r(x),\quad
      L_r,M_r\text{ real linear forms}\right\},
\]
where outer coefficients have been absorbed into the factors and
$\rho(0)=0$. Let $n_+(A)$ and $n_-(A)$ count positive and negative
eigenvalues, with multiplicities.

For every real symmetric matrix $A$,
\begin{equation}\label{eq:inertiawidth}
 \rho(A)=\max\{n_+(A),n_-(A)\}.
\end{equation}

Suppose $P_A=\sum_{r=1}^R L_rM_r$. The common kernel
$K=\bigcap_{r=1}^R\ker L_r$ has codimension at most $R$, and
$P_A$ vanishes identically on $K$. If the positive eigenspace of
$A$ had dimension greater than $R$, it would meet $K$ in a nonzero
vector, contradicting positive definiteness on that eigenspace.
Thus $n_+(A)\leq R$. The negative eigenspace gives $n_-(A)\leq R$.

For the reverse inequality, the real spectral theorem gives
\[
 P_A(x)=\sum_{i=1}^{p}a_i(x)^2-\sum_{j=1}^{q}b_j(x)^2,
 \qquad p=n_+(A),\quad q=n_-(A),
\]
where square roots of the absolute eigenvalues are incorporated
in the linear forms. Pair $\min(p,q)$ squares using
$a_i^2-b_i^2=(a_i+b_i)(a_i-b_i)$. Express each remaining square
or negative square as one product. The number of products is
$\min(p,q)+|p-q|=\max(p,q)$.
This is a direct consequence of classical real quadratic-form
theory \cite{hornjohnson2013}. It explains why matrix rank alone
does not determine real product width: a positive definite
$d\times d$ form needs $d$ products, whereas a form with inertia
$(r,r)$ needs only $r$ despite having rank $2r$.

\subsection{Exact width with homogeneous factor supports}
Fix positive integer grades $\mathbf q$ and a weighted degree $D$.
Group the coordinates as $x=(x_\gamma)_{\gamma\in\Gamma}$,
where $x_\gamma\in V_\gamma\simeq\R^{d_\gamma}$.
Let
\[
 \mathcal I_D=\{\gamma\in\Gamma:
                     \gamma<D/2,\ D-\gamma\in\Gamma\}.
\]
Every weighted-homogeneous quadratic of degree $D$ has the unique
block form
\begin{equation}\label{eq:quadblocks}
 P_A(x)=\sum_{\gamma\in\mathcal I_D}
       x_\gamma^{\mathsf T}C_\gamma x_{D-\gamma}
       +x_{D/2}^{\mathsf T}A_0x_{D/2}.
\end{equation}
The last term is absent if $D/2\notin\Gamma$; in that case
$A_0$ is an empty matrix with zero inertia and norm. Coordinates
whose grades have no partner contribute zero rows and columns to
$A$. Define $\rho_{\mathbf q,D}(A)$ by requiring in the definition
of $\rho(A)$ that each factor be supported in one grade and that
the two factor grades sum to $D$.

\begin{theorem}
\label{thm:gradedwidth}
For the quadratic in \eqref{eq:quadblocks},
\begin{equation}\label{eq:gradedwidth}
 \rho_{\mathbf q,D}(A)=\rho(A)
 =\sum_{\gamma\in\mathcal I_D}\operatorname{rank}(C_\gamma)
       +\max\{n_+(A_0),n_-(A_0)\}.
\end{equation}
An optimal grade-compatible decomposition is obtained from
singular-value decompositions of the $C_\gamma$ and paired
positive and negative squares of $A_0$.
\end{theorem}
\begin{proof}
On $V_\gamma\oplus V_{D-\gamma}$, the symmetric matrix of the
corresponding term is
\[
 \begin{pmatrix}0&C_\gamma/2\\
                 C_\gamma^{\mathsf T}/2&0\end{pmatrix}.
\]
Each nonzero singular value contributes the eigenvalue pair
$\pm\sigma_j(C_\gamma)/2$. The grade pairs are disjoint, so if
$r=\sum_\gamma\operatorname{rank}(C_\gamma)$, then
\[
 n_+(A)=r+n_+(A_0),\qquad n_-(A)=r+n_-(A_0).
\]
Identity~\eqref{eq:inertiawidth} gives the right side of
\eqref{eq:gradedwidth} as a lower bound even without support
restrictions. A singular-value decomposition gives
\[
 x_\gamma^{\mathsf T}C_\gamma x_{D-\gamma}
 =\sum_{j=1}^{\operatorname{rank}(C_\gamma)}
       \sigma_j(u_j^{\mathsf T}x_\gamma)
                 (v_j^{\mathsf T}x_{D-\gamma}),
\]
using exactly that many grade-compatible products. The paired-square
construction for \eqref{eq:inertiawidth} uses, within $V_{D/2}$,
$\max\{n_+(A_0),n_-(A_0)\}$ further products, whose factors
both have weight $D/2$. This attains the lower bound.
\end{proof}

An invertible change of coordinates within each grade preserves both
widths. Indeed, composition with that change and with its inverse
preserves admissible factorizations; equivalently, block ranks and
inertia are preserved by the associated matrix transformations.
Positive diagonal gates are a special case. Approximation errors in
a fixed Frobenius norm need not be preserved by such a coordinate
change.

\section{Optimal approximation and the cost of grading}\label{sec:approxquadratic}

\subsection{An unrestricted width budget}
Let $\alpha_1\geq\cdots\geq\alpha_p>0$ be the positive
eigenvalues of $A$, and let $\beta_1\geq\cdots\geq\beta_q>0$
be the magnitudes of its negative eigenvalues. Pad both lists by
zeros when needed.

For every integer $R\geq0$,
\begin{equation}\label{eq:quadapprox}
 \min_{B=B^{\mathsf T},\ \rho(B)\leq R}\|A-B\|_F^2
       =\sum_{j>R}\alpha_j^2+\sum_{j>R}\beta_j^2.
\end{equation}
An optimizer retains the $R$ largest positive eigenvalues and
the $R$ negative eigenvalues of largest magnitude, or all available
eigenvalues of either sign if fewer than $R$ exist.

For symmetric $A,B$ with decreasingly ordered eigenvalues
$\lambda_i,\mu_i$, respectively, the spectral trace inequality gives
\[
 \|A-B\|_F^2\geq\sum_i(\lambda_i-\mu_i)^2.
\]
To see the inequality, expand $\operatorname{tr}(AB)$ in orthonormal
eigenbases. The squared overlaps of the two bases form a doubly
stochastic matrix. Its decomposition into convex combinations of
permutation matrices and the rearrangement inequality give
$\operatorname{tr}(AB)\leq\sum_i\lambda_i\mu_i$;
see \cite{hornjohnson2013}. Equality holds when the eigenbases align.
By \eqref{eq:inertiawidth}, admissible $B$ has at most $R$
positive and at most $R$ negative eigenvalues. The least scalar
squared error keeps the largest $R$ values of each sign exactly
and replaces the rest by zero. These choices preserve the eigenvalue
ordering and are realized in the eigenbasis of $A$.
The admissibility condition is an inertia constraint, rather than
the usual matrix-rank constraint. In particular, a width-$R$
quadratic can have matrix rank as large as $2R$.

\subsection{Optimal allocation across grade blocks}
For \eqref{eq:quadblocks}, let $\sigma_{\gamma,j}$ be the
singular values of $C_\gamma$ in decreasing order, and let
$\alpha_{0,j},\beta_{0,j}$ be the positive eigenvalues and
negative eigenvalue magnitudes of $A_0$, again padded by zeros.
Define the finite lists of positive gains
\begin{equation}\label{eq:gains}
 b_{\gamma,j}=\frac{\sigma_{\gamma,j}^2}{2},\qquad
 b_{0,j}=\alpha_{0,j}^2+\beta_{0,j}^2.
\end{equation}
The midpoint list has length
$\max\{n_+(A_0),n_-(A_0)\}$. Pool these lists and arrange the
entries as $b_{(1)}\geq b_{(2)}\geq\cdots$, appending zeros.

\begin{theorem}
\label{thm:allocation}
Let $\mathcal Q_{\mathbf q,D}(R)$ be the symmetric matrices of
weighted-homogeneous quadratics of degree $D$ with
$\rho_{\mathbf q,D}\leq R$. Then
\begin{align}\label{eq:allocation}
 \min_{B\in\mathcal Q_{\mathbf q,D}(R)}\|A-B\|_F^2
       &=\|A\|_F^2-\sum_{j=1}^{R}b_{(j)},\\
 \|A\|_F^2&=\|A_0\|_F^2+\frac12
               \sum_{\gamma\in\mathcal I_D}\|C_\gamma\|_F^2.\notag
\end{align}
An optimizer is obtained by assigning the $R$ available product
units to the largest gains, retaining the corresponding singular
components in each cross-grade block and the corresponding paired
spectral components in the midpoint block.
\end{theorem}
\begin{proof}
Distinct blocks in \eqref{eq:quadblocks} occupy disjoint entries
of the symmetric matrix. Their squared errors therefore add,
with weight $1/2$ for each cross-grade matrix. If $r_\gamma$
products are assigned to a cross-grade block, its optimal
rank-$r_\gamma$ approximation retains its largest singular values,
with reduction $\sum_{j\leq r_\gamma}\sigma_{\gamma,j}^2/2$.
This is the usual singular-value approximation theorem
\cite{hornjohnson2013}. If $r_0$ products are assigned to the
midpoint block, formula~\eqref{eq:quadapprox} gives reduction
$\sum_{j\leq r_0}(\alpha_{0,j}^2+\beta_{0,j}^2)$.

By Theorem~\ref{thm:gradedwidth}, admissibility is exactly the
constraint $r_0+\sum_\gamma r_\gamma\leq R$ on these block
widths. Each gain list is nonincreasing. The largest $R$ gains
in their union can therefore be selected as prefixes of the
individual lists, choosing ties in prefix order. Every other
allocation has total gain no larger. The block approximations
just described attain this selection and prove the formula.
\end{proof}
The formula supplies an explicit finite construction once the
coefficient matrices are known. It is a result about approximating
a specified quadratic; it does not analyze learning those matrices
from samples or optimizing a factorized parameterization.

\subsection{A sharp comparison with unrestricted approximation}
For the fixed target matrix $A$ in \eqref{eq:quadblocks}, write
\begin{align*}
 E_R^{\mathrm{free}}(A)&=
   \min_{B=B^{\mathsf T},\,\rho(B)\leq R}\|A-B\|_F^2,\\
 E_R^{\mathrm{gr}}(A)&=
   \min_{B\in\mathcal Q_{\mathbf q,D}(R)}\|A-B\|_F^2.
\end{align*}
Both minima are attained by the explicit constructions above.
No assertion about closedness of higher-degree Chow-rank classes
is needed.

\begin{theorem}
\label{thm:sharpcomparison}
For every real weighted-homogeneous quadratic $A$ and integer
$R\geq0$,
\begin{equation}\label{eq:sharptwo}
 E_R^{\mathrm{free}}(A)\leq E_R^{\mathrm{gr}}(A)
                         \leq2E_R^{\mathrm{free}}(A).
\end{equation}
The constant two is optimal. If the positive eigenvalues of
$A_0$ and the magnitudes of its negative eigenvalues coincide
as lists, including multiplicities, then the two errors are
equal for every $R$. This includes $A_0=0$, and hence every
grading without a midpoint block.
\end{theorem}
\begin{proof}
Pool the positive numbers $\sigma_{\gamma,j}/2$ from all
cross-grade blocks and arrange them as $c_1\geq\cdots\geq c_r>0$.
They occur in the spectrum of $A$ with both signs.
Let $\alpha_{0,j},\beta_{0,j}$ be the midpoint lists from
\eqref{eq:gains}, padded by zeros, and put
\[
 C(k)=\sum_{i>k}c_i^2,\qquad
 U(k)=\sum_{j>k}\alpha_{0,j}^2,\qquad
 V(k)=\sum_{j>k}\beta_{0,j}^2.
\]
These tails are nonnegative and nonincreasing for integer $k\geq0$.
Let $K_R=\{0,\ldots,\min(R,r)\}$.
Independent selection of the positive and negative eigenvalues
in formula~\eqref{eq:quadapprox} gives
\begin{equation}\label{eq:freeallocation}
 E_R^{\mathrm{free}}
  =\min_{k\in K_R}\{C(k)+U(R-k)\}
   +\min_{k\in K_R}\{C(k)+V(R-k)\}.
\end{equation}
The graded construction keeps the same cross-grade components
with both signs, so Theorem~\ref{thm:allocation} gives
\begin{equation}\label{eq:gradedallocation}
 E_R^{\mathrm{gr}}
  =\min_{k\in K_R}\{2C(k)+U(R-k)+V(R-k)\}.
\end{equation}
For a fixed $k$, the largest $k$ pooled cross-grade singular
components can be chosen as prefixes within their blocks.
These formulas also hold when a sign has fewer than $R$
eigenvalues, by the zero-padding convention.

Choose minimizers $k_+$ and $k_-$ in \eqref{eq:freeallocation}.
Interchanging the two sign lists if necessary, suppose
$k_+\geq k_-$. Evaluate \eqref{eq:gradedallocation} at $k_-$.
Since $U(R-k_-)\leq U(R-k_+)$,
\begin{align*}
 E_R^{\mathrm{gr}}
 &\leq 2C(k_-)+U(R-k_-)+V(R-k_-)\\
 &\leq 2C(k_-)+U(R-k_+)+V(R-k_-)\\
 &\leq 2\{C(k_+)+U(R-k_+)+C(k_-)+V(R-k_-)\}\\
 &=2E_R^{\mathrm{free}}.
\end{align*}
The last inequality uses nonnegativity of all tails.
The other inequality in \eqref{eq:sharptwo} follows from inclusion
of the admissible sets.

If the midpoint lists coincide, then $U=V$, and
\eqref{eq:freeallocation}--\eqref{eq:gradedallocation} give equality.
For sharpness take grades $(1,2,3)$, $D=4$, $R=1$, and
\[
 P_A(x)=2x_1x_3+\sqrt2\,x_2^2.
\]
The eigenvalues of $A$ are $\sqrt2,1,-1$, so
$E_1^{\mathrm{free}}=1$. The two graded gains are both $2$,
and $\|A\|_F^2=4$, giving $E_1^{\mathrm{gr}}=2$.
\end{proof}
The comparison is for squared matrix error; for Frobenius
distances the sharp factor is $\sqrt2$.
It does not bound the ratio of best uniform function errors
by $\sqrt2$. The possible penalty arises because the two
signs of every cross-grade component share a common width
allocation, whereas the midpoint block can have unequal
positive and negative spectra.

\begin{example}
\label{ex:approxgap}
Give $(x_1,x_2,x_3)$ weights $(1,2,3)$ and consider
\[
 P(x)=12x_1x_3+7x_2^2,\qquad D=4.
\]
Its symmetric matrix has eigenvalues $7,6,-6$, so both its
unrestricted and grade-compatible exact widths are two.
For one grade-compatible product the two possible nonzero gains
are $12^2/2=72$ for $x_1x_3$ and $7^2=49$ for $x_2^2$.
Thus the optimal compatible approximation is $12x_1x_3$, with
squared matrix error $49$. Without the grading restriction,
the optimal width-one approximation retains eigenvalues $7,-6$:
\begin{align*}
 Q(x)&=7x_2^2-3(x_1-x_3)^2\\
 &=\bigl(\sqrt7x_2+\sqrt3(x_1-x_3)\bigr)
   \bigl(\sqrt7x_2-\sqrt3(x_1-x_3)\bigr).
\end{align*}
The omitted positive eigenvalue is $6$, giving squared error $36$.
The terms $x_1^2$ and $x_3^2$ make $Q$ nonhomogeneous for the
specified grading. The complete comparison is
\[
\begin{array}{c|ccc}
 R&0&1&2\\\hline
 \text{unrestricted squared error}&121&36&0\\
 \text{grade-compatible squared error}&121&49&0
\end{array}
\]
Hence equality of exact widths does not imply equality of the
best errors at every smaller width.
\end{example}

These errors use the Frobenius norm of the symmetric coefficient
matrix; they are not uniform function errors or unweighted norms
of the monomial coefficient vector. They imply the useful bound
\begin{equation}\label{eq:quaduniform}
 \sup_{\|x\|_2\leq B_x}|P_A(x)-P_B(x)|
 \leq B_x^2\|A-B\|_2\leq B_x^2\|A-B\|_F.
\end{equation}
The norm and the coordinate scale must therefore be specified
when using the allocation theorem as an approximation certificate.

\subsection{Coefficient error and prediction error}\label{sec:prediction}
The metric in Theorem~\ref{thm:sharpcomparison} should not be
identified with arbitrary prediction risk. Let $M=A-B$, and
suppose the coordinates of $x$ are independent and centered,
with variances $v_i$ and fourth moments $\mu_i$. Direct expansion
gives the standard identity
\begin{equation}\label{eq:fourthmoment}
 \E(x^{\mathsf T}Mx)^2
 =2\sum_{i,j}v_iv_j M_{ij}^2
  +\left(\sum_i v_iM_{ii}\right)^2
  +\sum_i(\mu_i-3v_i^2)M_{ii}^2.
\end{equation}
Only terms with indices occurring in pairs or four times survive;
the fourfold diagonal terms give the last correction. Thus even
for isotropic inputs, trace and diagonal errors can change which
matrix approximant predicts best. For standard Gaussian inputs,
\[
 \E(x^{\mathsf T}Mx)^2=2\|M\|_F^2+(\operatorname{tr}M)^2,
 \qquad
 \operatorname{Var}(x^{\mathsf T}Mx)=2\|M\|_F^2.
\]
Consequently the theorem is exactly a factor-two comparison for
variance of Gaussian prediction error, or for squared error after
centering each quadratic by its own expectation. The theorem
does not establish the same comparison for uncentered prediction risk.
When there is no midpoint block, both spectral constructions can
be chosen with zero diagonal blocks and zero trace, giving equal
risk under independent variance-one inputs as well as equal
coefficient error.

A distribution-dependent coefficient norm can be used without
changing the algebra if the covariance respects the grading.
For positive definite block-diagonal $\Sigma$, with one block
per grade, the change $x=\Sigma^{1/2}z$ preserves the factor
supports and inertia. Apply the theorem to
$\Sigma^{1/2}A\Sigma^{1/2}$ and transform the optimizer back.
For centered Gaussian $x$ this optimizes the variance of the prediction
error in the corresponding covariance-weighted Frobenius norm.
It still does not remove the trace contribution to uncentered
risk. Covariance mixing distinct grades need not preserve the
support pattern, and is outside this reduction.
The compression experiments in Section~\ref{sec:spectralexperiments}
use \eqref{eq:fourthmoment} to report population prediction error
alongside the coefficient guarantee, keeping the two objectives distinct.

\section{An exactly dilation-equivariant transformer block}
\label{sec:equivariant}

Within the graded transformer framework of Shaska
\cite{sh-95}, we specify a Sigma--Pi residual block
with an exact weighted-dilation law. We retain the softmax
attention and residual pattern of
\cite{vaswani2017} and use the invariant-score principle for
equivariant attention \cite{hutchinson2021}, with explicit weighted
radial coordinates. The joint normalization below yields a
continuous block even when individual tokens vanish. The action is a
\emph{common} positive dilation of all tokens; independent
rescaling of different tokens is a different requirement.

\subsection{Invariant normalization for queries and keys}
Choose a positive integer $a$ divisible by every $q_i$ and set
\begin{equation}\label{eq:radius}
 r_{\mathbf q}(x)=
    \left(\sum_{i=1}^{d}x_i^{2a/q_i}\right)^{1/(2a)},
 \qquad
 \nu_{\mathbf q}(x)_i=
    \frac{x_i}{r_{\mathbf q}(x)^{q_i}}\quad(x\ne0).
\end{equation}
The powers $2a/q_i$ are even integers. Hence $r_{\mathbf q}>0$
off the origin, both maps are smooth there, and
\begin{equation}\label{eq:radiuslaws}
 r_{\mathbf q}(\delta_t x)=t r_{\mathbf q}(x),\qquad
 \nu_{\mathbf q}(\delta_t x)=\nu_{\mathbf q}(x),\qquad
 |\nu_{\mathbf q}(x)_i|\leq1.
\end{equation}
The first two identities follow by substitution, and the third
follows from $r_{\mathbf q}(x)^{2a}\geq|x_i|^{2a/q_i}$.
Set $\nu_{\mathbf q}(0)=0$ when an algebraic extension to zero
is needed. This extension is generally discontinuous at zero;
it supplies an equivariance identity, not a uniform regularity
guarantee there.

For a token matrix $X$, let $\nu(X)$ denote rowwise application
of $\nu_{\mathbf q}$. Put $D_t=\diag(t^{q_1},\ldots,t^{q_d})$,
so that the common action is $X\mapsto XD_t$. Let
$W_Q,W_K\in\R^{d\times h}$ be arbitrary. Choose a
grade-preserving value map $B\in\R^{d\times d}$, meaning
\begin{equation}\label{eq:gradevalue}
 B_{ij}=0\quad\text{whenever }q_i\ne q_j;
 \qquad BD_t=D_tB.
\end{equation}
Define
\begin{equation}\label{eq:eqattention}
 \mathcal A_{\mathbf q}(X)=
   \softmax\!\left(
      \frac{(\nu(X)W_Q)(\nu(X)W_K)^{\mathsf T}}{\sqrt h}
               \right)XB.
\end{equation}
The normalization is used for queries and keys; values retain
their scaling. Because normalized queries and keys are invariant,
their learned linear maps need not preserve the input grades.

\begin{theorem}
\label{thm:equivariance}
Let $P:\R^d\to\R^d$ be polynomial, with $P_j$ either zero or
weighted-homogeneous of degree $q_j$. Define rowwise $P(H)$ and
\begin{equation}\label{eq:eqblock}
 H=X+\mathcal A_{\mathbf q}(X),\qquad
 \mathcal T_{\mathbf q}(X)=H+P(H).
\end{equation}
Then, for every $t>0$ and every token permutation matrix $\Pi$,
\begin{align}
 \mathcal A_{\mathbf q}(XD_t)&=\mathcal A_{\mathbf q}(X)D_t,
 &\mathcal T_{\mathbf q}(XD_t)&=\mathcal T_{\mathbf q}(X)D_t,
 \label{eq:dilationequiv}\\
 \mathcal A_{\mathbf q}(\Pi X)&=\Pi\mathcal A_{\mathbf q}(X),
 &\mathcal T_{\mathbf q}(\Pi X)&=\Pi\mathcal T_{\mathbf q}(X).
 \label{eq:tokenequiv}
\end{align}
These identities extend to finite compositions of such blocks.
The polynomial $P$ can be represented by finite-width
Sigma--Pi layers whose factors obey the support conditions in
Section~\ref{sec:factors}, separately for each output.
\end{theorem}
\begin{proof}
By \eqref{eq:radiuslaws}, dilation leaves the attention score
matrix, and hence its rowwise softmax, unchanged.
Equation~\eqref{eq:gradevalue} gives $(XD_t)B=(XB)D_t$,
proving the first identity in \eqref{eq:dilationequiv}.
It also gives $H(XD_t)=H(X)D_t$. Weighted homogeneity of each
$P_j$ means $P(HD_t)=P(H)D_t$, proving the residual identity.

Rowwise normalization commutes with token permutations.
The score matrix transforms by $S\mapsto\Pi S\Pi^{\mathsf T}$;
rowwise softmax obeys the same rule, and multiplication by
$\Pi XB$ gives the attention permutation law. Rowwise $P$ and
residual addition preserve it. Both equivariance laws are closed
under composition. Finally, expand each $P_j$ in monomials of
weighted degree $q_j$ and use the monomial construction in
Section~\ref{sec:representation}.
\end{proof}

Different output grades can require different factor profiles
and orders. A common implementation can pad products by constant
factors and share only those products whose grades match their
outputs. Arbitrary sharing or output mixing across grades would
invalidate the condition on $P_j$. Diagonal gates commute with
$D_t$ and can be included in the grade-preserving paths.
Token permutation equivariance assumes that there are no fixed
position-dependent masks or encodings.

\subsection{Bounds for the polynomial residual}\label{sec:stability}

The next elementary estimates supply the polynomial Lipschitz
constant in the block bound and the parameter sensitivity used
in Section~\ref{sec:statistics}.

If $|u_k|,|v_k|\leq F$ for $1\leq k\leq m$, where $F>0$, then
\begin{equation}\label{eq:productdifference}
 \left|\prod_{k=1}^{m}u_k-\prod_{k=1}^{m}v_k\right|
 \leq F^{m-1}\sum_{k=1}^{m}|u_k-v_k|.
\end{equation}

Replace factors one at a time to obtain
\[
 \prod_k u_k-\prod_k v_k
 =\sum_{k=1}^{m}(u_k-v_k)
       \left(\prod_{j<k}u_j\right)\left(\prod_{j>k}v_j\right),
\]
and take absolute values. Empty products equal one.

Let $\|z\|_\infty\leq B$, $\|w_{rk}\|_1\leq W$,
$|b_{rk}|\leq b_0$, $\sum_r|a_r|\leq A$, and $|c|\leq c_0$.
Set $F=WB+b_0>0$. Then
\begin{align}
 |f_\theta(z)|&\leq c_0+AF^m,\label{eq:amplitude}\\
 |f_\theta(z)-f_\theta(z')|
 &\leq AmWF^{m-1}\|z-z'\|_\infty
 \quad(\|z'\|_\infty\leq B).\label{eq:lipschitz}
\end{align}
Moreover,
\begin{align}
 \left|\frac{\partial f_\theta}{\partial w_{rki}}(z)\right|
 &\leq |a_r|B F^{m-1},&
 \left|\frac{\partial f_\theta}{\partial b_{rk}}(z)\right|
 &\leq |a_r|F^{m-1},\label{eq:gradients}\\
 \left|\frac{\partial f_\theta}{\partial a_r}(z)\right|
 &\leq F^m,&
 \frac{\partial f_\theta}{\partial c}(z)&=1.\notag
\end{align}

Each factor has absolute value at most $F$. Also
$|\ell_{rk}(z)-\ell_{rk}(z')|\leq W\|z-z'\|_\infty$.
The first two inequalities follow from the triangle inequality and
\eqref{eq:productdifference}. Differentiating a factor gives $z_i$ or $1$,
and leaves a product of $m-1$ factors, proving the remaining bounds.

The bounds are polynomial in $m$ when $A,W$ are controlled and
$F\leq1$. If $F>1$, the dependence on $m$ can be exponential.
Bounds on individual weights alone do not eliminate this growth.
Small products can also yield vanishing derivatives. These estimates
control function sensitivity and first derivatives on a bounded
domain; they do not establish convergence of gradient descent or
stability with respect to resampling a training set.

For the shared $p$-output layer, assume
$\max_j\sum_r|A_{jr}|\leq A$. Each scalar component has the bound
\eqref{eq:lipschitz}. Since $\|z-z'\|_\infty\leq\|z-z'\|_2$,
a Euclidean Lipschitz constant for the vector map is
\begin{equation}\label{eq:vectorlip}
 L_{\mathrm{poly}}\leq\sqrt p\,AmWF^{m-1}.
\end{equation}
Applied independently to the rows of a matrix, the same constant works
for the Frobenius norm. A preceding feature map with Lipschitz
constant $L_\phi$ contributes the additional factor $L_\phi$.

\subsection{Regularity and a concrete algebraic example}
Ordinary dot-product attention need not be globally Lipschitz on an unbounded input domain \cite{kim2021}. We use domain-specific estimates. Let $\mathcal K$ be a compact set of token matrices with every
row nonzero. Smoothness of $\nu_{\mathbf q}$ away from zero
implies a finite Lipschitz constant $L_\nu$ for its rowwise map on $\mathcal K$: a uniform derivative bound controls sufficiently close pairs in a neighborhood of $\mathcal K$, and boundedness controls the remaining pairs. Write
\[
 B_X=\sup_{X\in\mathcal K}\|X\|_F,
 \quad B_\nu=\sup_{X\in\mathcal K}\|\nu(X)\|_F\leq\sqrt{nd},
 \quad u_Q=\|W_Q\|_2,\quad u_K=\|W_K\|_2,\quad u_B=\|B\|_2.
\]

On $\mathcal K$, a Frobenius Lipschitz constant for
\eqref{eq:eqattention} is
\begin{equation}\label{eq:eqlip}
 L_{\mathcal A}\leq
 u_B\left(\sqrt n+
       \frac{B_XB_\nu L_\nu u_Qu_K}{\sqrt h}\right).
\end{equation}

Expanding the difference of the two query--key products bounds
the score difference by
$2B_\nu L_\nu u_Qu_K\|X-Y\|_F/\sqrt h$.
For a probability vector $p$, the softmax Jacobian
$J=\diag(p)-pp^{\mathsf T}$ is symmetric and has absolute
row sums $2p_i(1-p_i)\leq1/2$. Thus rowwise softmax is
$1/2$-Lipschitz in Frobenius norm, canceling the factor $2$.
The difference in attention weights
is multiplied by a value matrix with spectral norm at most
$B_Xu_B$. The other term is bounded using
$\|\softmax(S_Y)\|_2\leq\sqrt n$ and
$\|(X-Y)B\|_F\leq u_B\|X-Y\|_F$.
Together with a polynomial bound on the residual domain,
this yields $(1+L_{\mathcal A})(1+L_P)$ for
\eqref{eq:eqblock}. For stacks, the nonzero-token and boundedness
conditions must hold at each attention input, including hybrid
states when using the stack bound \eqref{eq:propagation}.
Adding a positive constant inside \eqref{eq:radius} generally
breaks the scaling identity. An ordinary layer normalization
also need not respect unequal grades. Exact equivariance and
regularity near zero therefore require separate treatment.

\begin{example}
\label{ex:eqblock}
For $\mathbf q=(1,1,2)$ one may take $a=2$, giving
\[
 r_{\mathbf q}(x)=(x_1^4+x_2^4+x_3^2)^{1/4}.
\]
Choose $B$ block diagonal with a $2\times2$ block on the first
two coordinates and a scalar on the third. A compatible polynomial
map has the form
\[
 P(x)=\begin{pmatrix}
       a_{11}x_1+a_{12}x_2\\
       a_{21}x_1+a_{22}x_2\\
       b x_3+c_1x_1^2+c_2x_1x_2+c_3x_2^2
      \end{pmatrix}.
\]
The third output combines a grade-two coordinate with quadratic
interactions of grade-one coordinates. Substitution of this $P$
into \eqref{eq:eqblock} gives a nonlinear, exactly equivariant
block for $(x_1,x_2,x_3)\mapsto(tx_1,tx_2,t^2x_3)$.
Its quadratic part can be implemented at the exact width given
by \eqref{eq:inertiawidth} on the first two coordinates.
\end{example}

\subsection{Joint normalization and continuity at zero}\label{sec:jointnormalization}
The discontinuity of a nonconstant degree-zero invariant at the
origin cannot be removed by a different continuous extension.
Indeed, if $g(\delta_t x)=g(x)$ and $g$ is continuous at zero,
then $t\downarrow0$ gives $g(x)=g(0)$ for every $x$.
Nevertheless, invariant attention weights can produce a continuous
equivariant output, because the values vanish at the origin.

For this purpose use a joint radius for all tokens:
\begin{align}\label{eq:jointradius}
 r_{\mathbf q}^{(n)}(X)
  &=\left(\sum_{a=1}^{n}\sum_{i=1}^{d}X_{ai}^{2a_*/q_i}\right)^{1/(2a_*)},\\
 \mathcal N_{\mathbf q}(X)_{ai}
  &=\frac{X_{ai}}{r_{\mathbf q}^{(n)}(X)^{q_i}}.\notag
\end{align}
where $a_*$ is a common multiple of the grades and $X\ne0$.
Set $\mathcal N_{\mathbf q}(0)=0$. The joint radius is unchanged by
permuting tokens and scales by $t$ under $X\mapsto XD_t$.
Thus $\mathcal N_{\mathbf q}$ is invariant under the common dilation
and equivariant under token permutations.

Replace $\nu(X)$ in \eqref{eq:eqattention} by
$\mathcal N_{\mathbf q}(X)$ and denote the resulting attention map by
$\mathcal A^{\mathrm{joint}}_{\mathbf q}$. It satisfies both
equivariance identities in Theorem~\ref{thm:equivariance}, is
smooth for $X\ne0$, and is continuous on all of
$\R^{n\times d}$, with value zero at $X=0$.
The polynomial residual block formed from this attention is
also globally continuous and obeys both identities.

The invariant-score and grade-preserving-value proof of
Theorem~\ref{thm:equivariance} applies without change.
Smoothness follows from \eqref{eq:jointradius} off the zero
matrix. If $S_X$ is the corresponding softmax matrix, then
$\|S_X\|_2\leq\sqrt n$, so
\[
 \|\mathcal A^{\mathrm{joint}}_{\mathbf q}(X)\|_F
       =\|S_XXB\|_F\leq\sqrt n\,\|B\|_2\|X\|_F.
\]
This proves continuity at zero even though $\mathcal N_{\mathbf q}$
is not continuous there. Polynomial maps are continuous, and
$P(0)=0$ because all output grades are positive. Residual
addition and composition preserve continuity and equivariance.
Joint normalization permits individual zero tokens as long as
the whole input is nonzero. The argument for \eqref{eq:eqlip}
applies on compact sets avoiding
the zero matrix, with $L_\nu$ replaced by a Lipschitz constant
for $\mathcal N_{\mathbf q}$. Continuity and the displayed amplitude
bound at zero alone do not establish a global Lipschitz bound.

\section{Certified compression of equivariant blocks}
\label{sec:compression}

\subsection{Width reduction for quadratic residuals}
Use the jointly normalized continuous block of
Section~\ref{sec:jointnormalization}, denoted here by
$\mathcal T_{\mathbf q}$. Assume its polynomial
residual has components
\[
 P_j(x)=L_j(x)+x^{\mathsf T}A_jx,\qquad 1\leq j\leq d,
\]
where $L_j$ is a linear form supported on grade $q_j$, and
the quadratic has weighted degree $q_j$; either may be zero.
For budgets $R_j\geq0$, let $\widetilde A_j$ be the graded
optimizers supplied by Theorem~\ref{thm:allocation}.
Set $\widetilde P_j=L_j+x^{\mathsf T}\widetilde A_jx$ and
leave attention unchanged.

\begin{theorem}
\label{thm:compression}
The compressed block is continuous and equivariant under
common weighted dilations and token permutations.
On any input set where every row $h_u$ of the attention
residual $H(X)$ satisfies $\|h_u\|_2\leq B_H$,
\begin{align}\label{eq:compression}
 \|\mathcal T_{\mathbf q}(X)
             -\widetilde{\mathcal T}_{\mathbf q}(X)\|_F
 &\leq\sqrt n\,B_H^2
       \left(\sum_{j=1}^{d}E_{R_j}^{\mathrm{gr}}(A_j)\right)^{1/2}\\
 &\leq\sqrt{2n}\,B_H^2
       \left(\sum_{j=1}^{d}E_{R_j}^{\mathrm{free}}(A_j)\right)^{1/2}.
 \notag
\end{align}
The factor $\sqrt2$ in the second bound can be omitted when
every midpoint block is zero. Width budgets are per output;
no optimality under shared factors across outputs is asserted.
\end{theorem}
\begin{proof}
Each approximant retains its output's weighted degree, so
Theorem~\ref{thm:equivariance} and the continuity argument in
Section~\ref{sec:jointnormalization} still apply.
The $j$th difference at row $h_u$ is
$h_u^{\mathsf T}(A_j-\widetilde A_j)h_u$, with absolute value
at most $B_H^2\|A_j-\widetilde A_j\|_F$.
Squaring and summing over rows and outputs gives the first
bound. Theorem~\ref{thm:sharpcomparison} gives the second
bound and its no-midpoint improvement.
\end{proof}
A sufficient row bound is
$B_H=(1+\sqrt n\,\|B\|_2)B_X$ when $\|X\|_F\leq B_X$,
by the amplitude estimate in Section~\ref{sec:jointnormalization}.
The linear forms remain exact and have an additional
parameter cost. Matrix Frobenius optimality does not imply
optimality of the resulting uniform output-error bound.
This construction compresses known coefficients; it does
not solve their estimation from data. The fitted-matrix experiment
in Section~\ref{sec:fittedcompression} retains that estimation
step, while Section~\ref{sec:spectralexperiments} isolates the
coefficient approximation and its distribution-dependent risk.

\subsection{Coordinate pruning with a uniform factor bound}
The quadratic construction reduces the number of products.
Coordinate pruning instead removes selected inputs to all products
and applies at any order. We first give a bound using one common
factor budget, then refine it using the individual budgets.

Let $z_i=s_i\phi_i(x)$, where $0\leq s_i\leq1$ and
$|\phi_i(x)|\leq B_i$. Let $z^S$ be obtained by setting $z_i=0$
for $i\notin S$. Suppose both full and truncated factors have absolute
value at most $F>0$ on the domain. Then
\begin{equation}\label{eq:prunefine}
 |f_\theta(z)-f_\theta(z^S)|
 \leq F^{m-1}\sum_{r=1}^{R}|a_r|
       \sum_{k=1}^{m}\sum_{i\notin S}|w_{rki}|s_i B_i.
\end{equation}
In particular, if $B_i\leq B_0$, $\|w_{rk}\|_1\leq W$,
$\sum_r|a_r|\leq A$, and $s_i\leq\tau$ for $i\notin S$, then
\begin{equation}\label{eq:prunecoarse}
 \sup_x|f_\theta(z)-f_\theta(z^S)|
 \leq AmWF^{m-1}B_0\tau.
\end{equation}

The difference between the full and truncated $rk$th factors is at most
$\sum_{i\notin S}|w_{rki}|s_i B_i$. Apply
\eqref{eq:productdifference} within each product, then sum with weights
$|a_r|$. The coarse bound follows by bounding each inner sum by
$WB_0\tau$.
A common sufficient factor bound is
$F=WB_0+b_0$, which applies to both $z$ and $z^S$.
Once $S$ is chosen, the truncated function can be stored with only
$|S|$ coefficients in each factor. This gives the parameter reduction
in \eqref{eq:params}; a dense multiplication by zero weights would
not by itself yield the corresponding implementation saving.

\subsection{Multiplicative pruning in arbitrary order}
For \eqref{eq:layer}, now in $d$ coordinates, let
$z_i=s_i\phi_i(x)$, where $0\leq s_i\leq1$ and
$|\phi_i(x)|\leq B_i$. The features can depend on the full
input; write $u(x)=(\phi_1(x),\ldots,\phi_d(x))$ for their
joint feature vector. Set $z^S=M_Sz$, and define
\begin{equation}\label{eq:factorbudgets}
 M_{rk}=|b_{rk}|+\sum_i|w_{rki}|s_iB_i,\qquad
 \Delta_{rk}(S)=\sum_{i\notin S}|w_{rki}|s_iB_i.
\end{equation}

\begin{theorem}
\label{thm:multiprune}
For the features, gates, and mask defined above,
\begin{align}
 \sup_x|f_\theta(z)-f_\theta(z^S)|
 &\leq E(S),\label{eq:multiprune}\\
 E(S)&=\sum_{r=1}^{R}|a_r|
       \left[\prod_{k=1}^{m}M_{rk}
          -\prod_{k=1}^{m}\bigl(M_{rk}-\Delta_{rk}(S)\bigr)\right].
       \notag
\end{align}
Moreover,
\begin{equation}\label{eq:multipruneupper}
 E(S)\leq\sum_r|a_r|\sum_{k=1}^{m}
                 \Delta_{rk}(S)\prod_{j\ne k}M_{rj}.
\end{equation}
The value $E(S)$ is unchanged by independent nonzero rescalings
of the factors, accompanied by the compensating rescaling of
the outer coefficient of each product. If all $a_r,b_{rk},w_{rki}$
are nonnegative and the entire box $\prod_i[-B_i,B_i]$ is available
for $u$, equality holds in \eqref{eq:multiprune} at $u_i=B_i$.
\end{theorem}
\begin{proof}
For each product write its full factor as $v_k+d_k$, where $v_k$
is retained. Then $|v_k|\leq M_{rk}-\Delta_{rk}$ and
$|d_k|\leq\Delta_{rk}$. Expanding
$\prod_k(v_k+d_k)-\prod_kv_k$ over all nonempty subsets of
discarded factors and taking absolute values bounds the product
error by
\[
 \sum_{\varnothing\ne I\subseteq\{1,\ldots,m\}}
       \prod_{k\in I}\Delta_{rk}
       \prod_{k\notin I}(M_{rk}-\Delta_{rk})
 =\prod_kM_{rk}-\prod_k(M_{rk}-\Delta_{rk}).
\]
Sum with weights $|a_r|$ to obtain \eqref{eq:multiprune}.
Telescoping the last difference, and bounding every retained
factor by $M_{rk}$, gives \eqref{eq:multipruneupper}.

If $\ell_{rk}$ is replaced by $t_{rk}\ell_{rk}$ with
$t_{rk}\ne0$, both $M_{rk}$ and $\Delta_{rk}$ are multiplied
by $|t_{rk}|$. Replacing $a_r$ by $a_r/\prod_k t_{rk}$
cancels the resulting factor in its contribution to $E(S)$.
For nonnegative coefficients at the positive corner of the box,
all factor bounds and all triangle inequalities in the expansion
are equalities. The constant $c$ cancels from the difference.
\end{proof}
The formula uses no divisions and remains valid when a factor
bound is zero. If $M_{rk}\leq F$, \eqref{eq:multipruneupper}
recovers the coarser bound \eqref{eq:prunefine}; the
multiplicative expression can be smaller. It is nonincreasing as the retained set grows.
Sharpness on a full box does not imply attainability for a
particular feature map whose coordinates obey additional relations.
The certificate applies to a fixed factorization and does not
claim invariance under replacing it by a different decomposition
of the same polynomial.

When each feature has its assigned dilation grade and each output
polynomial is homogeneous, masking preserves that output grade.
The numerical certificate alone only requires bounded features.

\subsection{Propagation through a stack}
Let $B_1,\ldots,B_L$ be blocks and let
$\widetilde B_1,\ldots,\widetilde B_L$ be their truncated versions.
Suppose, on domains containing the intermediate states in the
hybrid compositions of these maps, that
\[
 \|B_\ell(Z)-\widetilde B_\ell(Z)\|\leq\varepsilon_\ell,
 \qquad \Lip(B_\ell)\leq L_\ell.
\]
Then
\begin{equation}\label{eq:propagation}
 \|B_L\circ\cdots\circ B_1(X)
       -\widetilde B_L\circ\cdots\circ\widetilde B_1(X)\|
 \leq\sum_{\ell=1}^{L}\varepsilon_\ell
                           \prod_{j=\ell+1}^{L}L_j.
\end{equation}

Consider the $L+1$ compositions that use the truncated maps in
positions $1,\ldots,\ell$ and the original maps in positions
$\ell+1,\ldots,L$, for $0\leq\ell\leq L$.
Consecutive compositions have identical inputs to their differing
$\ell$th block. The change there is at most
$\varepsilon_\ell$ and is multiplied by at most
$\prod_{j>\ell}L_j$ through the common remaining blocks.
Sum their differences by the triangle inequality.

For a pruned $p$-output sublayer with component certificates
$E_{\ell,j}$, take
$\varepsilon_\ell=\sqrt{n\sum_j E_{\ell,j}^2}$.
For quadratic width reduction, use \eqref{eq:compression}.
The block constants can be bounded by
$(1+L_{\mathcal A})(1+L_P)$ on the specified domains.
Those domains must include all hybrid states, not just the
original forward trajectory. Bounds using normalized attention
require the corresponding nonzero and boundedness conditions.

A shared $p$-output order-$m$ layer costs
$O(nRm(s+1)+npR)$ operations for $n$ tokens.
Masking reduces cost only if discarded coefficients are omitted
from the stored computation. Dense attention still costs
$O(nd(d+h)+n^2(d+h))$ for one head, since the values $XB$
have $d$ columns.
Independent quadratic heads require
$O(nd\sum_j R_j)$ factor-evaluation operations, in addition
to their retained linear maps.

\section{Approximation beyond quadratic layers}\label{sec:approximation}

The sharp comparison in Section~\ref{sec:approxquadratic} concerns
a prescribed quadratic and a fixed width budget. Here we place it
within the broader approximation properties of polynomial layers.
Classical polynomial approximation gives density when both order
and width may grow. Fixed weighted degree is more restrictive;
radial lifting supplies a continuous homogeneous extension of
the model class. This distinction motivates the empirical comparison
between polynomial layers and a neural predictor that obeys the
same dilation law through normalization.

\subsection{Polynomial approximation through fixed features}

Let $K$ be a compact subset of a Euclidean space, and let
$\psi:K\to\R^s$ be continuous and injective.
Allow biases and unrestricted real coefficients in
\eqref{eq:layer}, and let both $m$ and $R$ vary.
Then $\{f_\theta\circ\psi\}$ is uniformly dense in $C(K)$.

The map $\psi$ is a homeomorphism from the compact space $K$ onto
$\psi(K)$. For $g\in C(K)$, the function $g\circ\psi^{-1}$ is
continuous on $\psi(K)$. Real polynomials contain constants and
separate points on this compact subset of $\R^s$, so the real
Stone--Weierstrass theorem gives a polynomial approximation with
arbitrarily small uniform error. The monomial construction in Section~\ref{sec:representation}
represents that polynomial by a finite-width interaction layer.

Injectivity can be weakened for an individual target: it is enough
that $g=\widetilde g\circ\psi$ for some continuous
$\widetilde g$ on $\psi(K)$. For example, a coordinate-pruned model
can approximate targets that depend only on retained coordinates.
If $\psi(x)=\psi(x')$ but $g(x)\ne g(x')$, every model over $\psi$
has uniform error at least $|g(x)-g(x')|/2$.
This applies both to discarded coordinates and to even-power feature
maps that identify opposite signs.

This argument does not give density at fixed order or fixed width,
nor under one fixed coefficient bound. With identity features, the
fixed-order class lies in the finite-dimensional closed space of
polynomials of degree at most $m$. Nor does a noninjective attention
backbone automatically satisfy the injectivity assumption. A head
over a representation of a full sequence must retain the information
needed by the target; a bypass of the original coordinates is one
way to ensure this when architecturally available.

This density argument concerns the unrestricted head,
not the grade-compatible polynomial class at a fixed output
degree. For positive weights, the entire space of polynomials
of that weighted degree is finite-dimensional, as counted by
\eqref{eq:hilbert}, and its restriction to any fixed compact
domain is closed. Increasing width alone
cannot make it dense in an arbitrary infinite-dimensional
space of continuous targets. The dilation-equivariant block in
Section~\ref{sec:equivariant} is a structural restriction, and
its equivariance theorem is not a universality theorem.

Let $g:[0,1]^s\to\R$ be $L_g$-Lipschitz in Euclidean norm.
For each integer $t\geq1$, there is a layer with
$m=st$ and $R\leq(t+1)^s$ such that
\begin{equation}\label{eq:bernstein}
 \|f_\theta-g\|_\infty\leq \frac{L_g}{2}\sqrt{\frac{s}{t}}.
\end{equation}
The same approximation can be expressed in positively gated
coordinates $z_i=s_i x_i$ when every $s_i>0$.

Use the tensor-product Bernstein polynomial
\[
 B_tg(x)=
 \sum_{\nu\in\{0,\ldots,t\}^s}g(\nu/t)
       \prod_{i=1}^{s}\binom{t}{\nu_i}
              x_i^{\nu_i}(1-x_i)^{t-\nu_i}.
\]
Every summand is a coefficient times a product of $st$ affine factors,
and there are $(t+1)^s$ summands. If independent
$Y_i\sim\operatorname{Binomial}(t,x_i)$, then
$B_tg(x)=\E g(Y/t)$. Hence
\[
 |B_tg(x)-g(x)|
 \leq L_g\E\|Y/t-x\|_2
 \leq L_g\left(\sum_i\frac{x_i(1-x_i)}{t}\right)^{1/2}
 \leq\frac{L_g}{2}\sqrt{\frac{s}{t}}.
\]
For gated coordinates, replace $x_i$ by $z_i/s_i$ in every factor.
This construction displays the possible growth in width explicitly.
Taking $t\geq L_g^2s/(4\varepsilon^2)$ suffices for error
$\varepsilon$, but the resulting width can be very large.
The inverse gates $1/s_i$ can also produce large coefficients.
Approximation, small width, and a fixed norm budget are distinct
requirements.

\subsection{Approximation of homogeneous targets by radial lifting}
The sphere characterization of homogeneous maps \cite{herbreteau2023} and normalization wrappers \cite{saied2026} motivate the following weighted version. There is a compatible approximation statement if polynomial
interactions are applied to invariant normalized features and
their output is multiplied by a radial factor. This enlarges
the class beyond polynomials in the original coordinates.
Let
\[
 \Sigma_{\mathbf q}=\{x:r_{\mathbf q}(x)=1\}.
\]
It is compact, and every nonzero $x$ has the unique decomposition
$x=\delta_{r_{\mathbf q}(x)}\nu_{\mathbf q}(x)$ with
$\nu_{\mathbf q}(x)\in\Sigma_{\mathbf q}$.

Let $D>0$ and let $g:\R^d\to\R$ be continuous with
$g(\delta_t x)=t^Dg(x)$ for every $t>0$.
For every $\varepsilon>0$ there is a finite-width, finite-order
layer $f_\theta$ of the form \eqref{eq:layer} such that
\begin{equation}\label{eq:radialhead}
 H_\theta(x)=
 \begin{cases}
 r_{\mathbf q}(x)^D f_\theta(\nu_{\mathbf q}(x)),&x\ne0,\\
 0,&x=0
 \end{cases}
\end{equation}
is continuous, is weighted-homogeneous of degree $D$, and satisfies
\begin{equation}\label{eq:radialerror}
 |H_\theta(x)-g(x)|\leq\varepsilon r_{\mathbf q}(x)^D
 \quad\text{for all }x\in\R^d.
\end{equation}
In particular, its uniform error on
$\{x:r_{\mathbf q}(x)\leq B\}$ is at most
$\varepsilon B^D$.

Polynomials restricted to the compact set $\Sigma_{\mathbf q}$
contain constants and separate points. Stone--Weierstrass gives
a polynomial $p$ with
$\sup_{\Sigma_{\mathbf q}}|p-g|\leq\varepsilon$.
Represent it by the monomial construction in
Section~\ref{sec:representation}. For $x\ne0$,
homogeneity and the radial decomposition give
$g(x)=r_{\mathbf q}(x)^Dg(\nu_{\mathbf q}(x))$,
which proves \eqref{eq:radialerror}. Both the radial law and
invariance of $\nu_{\mathbf q}$ give the homogeneity of
$H_\theta$. It is continuous away from zero. Since $p$ is
bounded on $\Sigma_{\mathbf q}$ and $D>0$, its product with
$r_{\mathbf q}(x)^D$ tends to zero as $x\to0$.
Also $g(0)=0$ by its homogeneity and continuity, completing
the claims at the origin.
For example, with all grades equal to one and $D=1$, the radial
head $r_{\mathbf q}(x)$ uses the constant polynomial $p=1$
and represents the Euclidean norm when $a=1$. It is homogeneous
and continuous but is not a linear polynomial.
For vector outputs the construction applies componentwise with
their respective positive grades. This approximation applies to
an explicitly lifted head, not to the fixed-degree
polynomial residuals in \eqref{eq:eqblock} or to arbitrary
equivariant sequence maps.

\section{Capacity and sample complexity for a fixed feature map}
\label{sec:statistics}

The compression certificates quantify deterministic approximation
error. To connect coordinate removal to statistical error, we now
combine them with a standard covering argument for a bounded
polynomial head over fixed features. This yields an explicit
pruning--estimation tradeoff \eqref{eq:tradeoff}. Let
$\psi:\mathcal X\to[-B,B]^d$ be a measurable feature map fixed
independently of the training sample. It may include a frozen attention
backbone and fixed gates. A support $S$ of size $s\geq1$ selects the
coordinates used by a scalar interaction layer.
Every parameter, including $c$ and $a_r$, belongs to $[-T,T]$,
where $T\geq1$. Set
\begin{equation}\label{eq:capacityconstants}
 P=1+R+Rm(s+1),\qquad
 F_T=T(sB+1),\qquad C_\theta=1+R(m+1)F_T^m.
\end{equation}

For a fixed support, any two parameter vectors in $[-T,T]^P$ satisfy
\begin{equation}\label{eq:parametersensitivity}
 \sup_x|f_\theta(P_S\psi(x))-f_{\theta'}(P_S\psi(x))|
 \leq C_\theta\|\theta-\theta'\|_\infty.
\end{equation}

Every factor has magnitude at most $F_T$. The sum of the absolute
partial derivatives with respect to $c$ and the $a_r$ is at most
$1+RF_T^m$. The sum for all factor coefficients and biases is at most
\[
 RmT(sB+1)F_T^{m-1}=RmF_T^m.
\]
Integrate the directional derivative along the straight segment
between $\theta$ and $\theta'$, which remains in the parameter cube.

Let $\ell(u,y)\in[0,1]$ be $L_\ell$-Lipschitz in $u$ uniformly in
$y$, with $L_\ell>0$. For $N$ independent identically distributed
observations $(X_j,Y_j)$, define
\[
 \mathcal R(f)=\E\,\ell(f(X),Y),\qquad
 \widehat{\mathcal R}_N(f)=\frac1N\sum_{j=1}^{N}\ell(f(X_j),Y_j).
\]
These assumptions apply to bounded Lipschitz regression losses and
suitable surrogate losses. They do not include the discontinuous
zero--one loss.

Let $\mathcal H$ be the class above on a single fixed support, or
the union over a prescribed family of $J$ supports of size $s$.
For every fixed $\eta>0$ and $\delta\in(0,1)$, with probability at least
$1-\delta$,
\begin{equation}\label{eq:gen}
 \sup_{f\in\mathcal H}|\mathcal R(f)-\widehat{\mathcal R}_N(f)|
 \leq 2L_\ell C_\theta\eta+
 \sqrt{\frac{P\log(1+2T/\eta)+\log(2J/\delta)}{2N}}.
\end{equation}
Here $J=1$ for a fixed support, and one may take
$J=\binom ds$ when the support is selected from all size-$s$ subsets.

Partition each interval $[-T,T]$ into at most
$1+2T/\eta$ subintervals of length at most $\eta$, and choose one
representative per cell in the parameter cube. This gives a net of
at most $(1+2T/\eta)^P$ points in the $\ell_\infty$ metric.
For all supports together the number of representatives is at most
$M=J(1+2T/\eta)^P$.

Hoeffding's inequality \cite{hoeffding1963} and a union bound give,
simultaneously at all representatives,
\[
 |\mathcal R-\widehat{\mathcal R}_N|
 \leq\sqrt{\frac{\log(2M/\delta)}{2N}}
\]
with probability at least $1-\delta$. The sensitivity bound \eqref{eq:parametersensitivity}
changes every loss by at most $L_\ell C_\theta\eta$ when a
representative is replaced by a parameter in its cell. The population
and empirical risks each incur this amount. Summing the two errors
proves \eqref{eq:gen}.

For $\varepsilon,\delta\in(0,1)$, a sufficient sample size for
uniform deviation at most $\varepsilon$ is
\begin{equation}\label{eq:samples}
 N\geq\frac{2}{\varepsilon^2}
 \left[
 P\log\!\left(1+\frac{8T L_\ell C_\theta}{\varepsilon}\right)
 +\log\!\left(\frac{2J}{\delta}\right)
 \right].
\end{equation}
On the same event, if $\widehat f\in\mathcal H$ satisfies
\[
 \widehat{\mathcal R}_N(\widehat f)
 \leq\inf_{f\in\mathcal H}\widehat{\mathcal R}_N(f)+\xi,
\]
then
$\mathcal R(\widehat f)\leq\inf_{f\in\mathcal H}\mathcal R(f)
 +2\varepsilon+\xi$.

Choose $\eta=\varepsilon/(4L_\ell C_\theta)$ in
\eqref{eq:gen}. The first term is
$\varepsilon/2$, and \eqref{eq:samples} bounds the second by the
same quantity. For excess risk, apply the uniform bound once to
$\widehat f$ and once to an arbitrary comparator, use the empirical
optimization inequality, and take an infimum.

The width $R$ enters through both $P$ and $C_\theta$. The latter can
grow exponentially in $m$, but appears logarithmically in
\eqref{eq:samples}. The parameter count and the needed width for a
given approximation must still be included. For data-selected
supports, the extra cost is $\log\binom ds\leq s\log(ed/s)$.
Selecting $R$, $m$, or a gate map from additional candidates would
require accounting for those choices as well.

On the uniform-deviation event ensured by \eqref{eq:samples}, let
$\widehat f$ have empirical optimization error $\xi$ in the retained
class $\mathcal H$. Let $f_{\mathrm{full}}$ be any full-coordinate
layer whose truncation $f_S$ belongs to $\mathcal H$, and suppose
$\sup_x|f_{\mathrm{full}}(x)-f_S(x)|\leq E_S$.
Then
\begin{equation}\label{eq:tradeoff}
 \mathcal R(\widehat f)
 \leq \mathcal R(f_{\mathrm{full}})
       +L_\ell E_S+2\varepsilon+\xi.
\end{equation}
One may use the bound \eqref{eq:prunefine} or the
rescaling-invariant certificate of Theorem~\ref{thm:multiprune}
for $E_S$.

The Lipschitz property of the loss gives
$\mathcal R(f_S)\leq\mathcal R(f_{\mathrm{full}})+L_\ell E_S$.
Use $f_S$ as the comparator in the preceding excess-risk bound.
Equation~\eqref{eq:tradeoff} states the tradeoff needed to justify
effective dimension: removing coordinates reduces the size of the
retained model but incurs a quantified approximation cost.
If the backbone, gates, or exponents are trained on the same sample,
they are not covered by the fixed-feature argument. A joint bound
must control those parameters too, or use an independent sample to
fit the head conditional on a frozen representation.

The resulting distinction is important for interpreting the experiments:
a smaller admissible class can improve estimation, but the fixed-feature
bound does not predict the optimization behavior of jointly learned
factors. The squared-loss experiments use noisy labels and unconstrained
regularized factors, so they are not direct numerical tests of
\eqref{eq:gen}. The comparisons below therefore separate coefficient fitting,
factor fitting, and compression instead of treating a parameter count
as a guarantee of learned accuracy.

\section{Learning and compression experiments}\label{sec:experiments}

The mathematical analysis separates representation, compression,
and estimation. The experiments follow the same distinction.
Coefficient regression isolates the admissible monomial set;
factor learning and a scaling-aware neural baseline distinguish
that restriction from exact dilation consistency. Growing-dimensional
bilinear tasks then test the effect of low product width.
Compression of fitted and prescribed quadratics compares the
spectral guarantee with prediction error. After the structural
misspecification controls, Section~\ref{sec:pressureexperiments}
examines physically motivated grading on measured pressure drops.
The studies concern interaction layers rather than downstream
performance of a complete transformer.

\subsection{Tasks, shared protocol, and evaluation}\label{sec:empiricalprotocol}
The following protocol concerns the controlled algebraic experiments;
the measured-data protocol is specified separately in
Section~\ref{sec:pressureexperiments}.
The three named targets are the determinant $x_1x_4-x_2x_3$ of a
$2\times2$ matrix, with grades $(1,2,2,3)$ and weighted degree
$D=4$; the determinant of a $3\times3$ matrix $X=(x_{ij})$, with
$q_{ij}=i+j-1$ and $D=9$; and the discriminant of the monic cubic
$z^3+az^2+bz+c$,
\[
 \Delta(a,b,c)=a^2b^2-4b^3-4a^3c-27c^2+18abc,
 \qquad \mathbf q=(1,2,3),\quad D=6.
\]
The grades are supplied from these formulas, not inferred from
training data. The bilinear family and quadratic compression
matrices are specified with their respective experiments below.

For learning and noisy coefficient estimation, base coordinates
are independent and uniform on $[-1,1]$. Each task and seed has
disjoint training, validation, and test samples. Training and
validation labels have independent Gaussian noise with standard
deviation equal to $10\%$ of the clean training-target root mean
square, recomputed for each training size. This training-only
scalar also normalizes outputs for nonlinear fitting. Test labels
are exact. Within each comparison, all models share the same
splits and noise realizations. Reported $N$ counts training pairs;
validation uses an additional 128 pairs for the named targets and
fitted quadratic, and 256 for the bilinear family. Each test set
contains 4096 independent base inputs. The coefficient-learning
curves use nested training sets with
$N\in\{16,32,64,128,256,512\}$; the other sizes and seed counts
are stated with their results. The known-matrix compression sweep
uses exact population risks instead of finite test sets.

For a finite test set we report normalized mean squared error,
\[
 \operatorname{NMSE}(f)=
 \frac{\sum_{x\in\mathcal D_{\rm test}}(f(x)-g(x))^2}
      {\sum_{x\in\mathcal D_{\rm test}}g(x)^2}.
\]
Dilation tests apply $\delta_t$ to the same base points. The named
targets and fitted-quadratic comparison use
$t\in\{1/2,1,2,4\}$, with $t=2$ the primary shifted comparison
fixed before fitting; the bilinear and spectral comparisons use
$t=1,2$. When predictor and target both have weighted degree $D$,
the numerator and denominator multiply by $t^{2D}$, so their NMSE
is exactly unchanged. This verifies the implemented scaling law;
the magnitude of the error remains an empirical quantity.
The scaling-aware neural and bilinear studies also test the
coordinate shift $x_i\mapsto s_ix_i$, with
$s_i=2^{-1+2(i-1)/(d-1)}$. This is not a common weighted dilation
and its error is not protected by that identity.

All penalties, initializations, and original-versus-continued fits
are selected by noisy validation error, never by test results.
Tables report arithmetic means and sample standard deviations
across paired seeds. Bootstrap intervals resample those seed pairs.
The scaling-aware, dimensional, and spectral protocols were fixed
after the initial studies and before their own reported runs;
this is not an independent preregistration. The post-run budget
checks and numerical tie-rule clarification are identified below.

Separate check seeds test analytic gradients against finite
differences, scaling identities, and population moments.
The separate synthetic-experiment \texttt{experiments/} directory contains the
protocols, data generators, fitting code, all seed-level results
and termination statuses, and the scripts generating the tables
and figure; it is distinct from the measured-data release in Section~\ref{sec:pressureexperiments}. Computation uses Python 3.12.14, NumPy 1.26.4, and
SciPy 1.13.1 on macOS x86-64, with CPU float64 arithmetic and
one BLAS thread.

\subsection{Isolating the benefit of the grading}\label{sec:coefficientlearning}
We first fit polynomial coefficients by ridge regression to
separate the restriction on admissible interactions from nonconvex
factor optimization. The graded model uses every monomial of the
specified weighted degree and the target's possible ordinary
degrees: degree two for the first determinant, degree three for
the second, and degrees two through four for the discriminant.
The ordinary-degree baseline receives the same ordinary-degree
information, but admits all monomials at those degrees. A full
polynomial baseline also admits lower degrees. An incorrect-grading
control cyclically permutes the grade tuple while retaining $D$;
it has the same number of coefficients as the correctly graded
model. No model is given the target's nonzero coefficient values.
The support is determined by the prescribed grades and ordinary
degrees. For the cubic discriminant, these constraints select
exactly its five monomials; for the determinants, the admissible
graded space also contains monomials absent from the target.

Polynomial columns are divided by their training root mean square,
without centering. The ridge penalty in the mean-square objective
is selected from
$\{0,10^{-8},10^{-6},10^{-4},10^{-3},10^{-2},10^{-1},1\}$
using noisy validation data.
Singular-value decomposition gives the minimum-norm solution at
zero penalty. We use 20 paired seeds. The graded coefficient
counts are $4,31,5$, compared with $10,165,31$ for the respective
ordinary-degree baselines and $15,220,35$ for full polynomials.

\begin{table}[tbp]
\centering
\small
\setlength{\tabcolsep}{4pt}
\begin{tabular}{llrrr}
\hline
Task & Model & Coeff. & NMSE, $t=1$ & NMSE, $t=2$ \\
\hline
Det. $2\times2$ & Graded polynomial & 4 & $(3.46\pm3.54)\,10^{-4}$ & $(3.46\pm3.54)\,10^{-4}$ \\
 & Ordinary-degree & 10 & $(7.92\pm4.67)\,10^{-4}$ & $(2.58\pm2.08)\,10^{-3}$ \\
 & Full polynomial & 15 & $(1.36\pm0.73)\,10^{-3}$ & $(3.09\pm2.26)\,10^{-3}$ \\
 & Incorrect grades & 4 & $1.014\pm0.012$ & $1.062\pm0.055$ \\
\hline
Det. $3\times3$ & Graded polynomial & 31 & $(3.77\pm1.08)\,10^{-3}$ & $(3.77\pm1.08)\,10^{-3}$ \\
 & Ordinary-degree & 165 & $0.233\pm0.056$ & $7.848\pm4.124$ \\
 & Full polynomial & 220 & $0.385\pm0.058$ & $8.869\pm4.887$ \\
 & Incorrect grades & 31 & $1.089\pm0.027$ & $2.737\pm0.922$ \\
\hline
Cubic discr. & Graded polynomial & 5 & $(4.37\pm2.78)\,10^{-4}$ & $(4.37\pm2.78)\,10^{-4}$ \\
 & Ordinary-degree & 31 & $(5.17\pm2.29)\,10^{-3}$ & $22.386\pm33.691$ \\
 & Full polynomial & 35 & $(5.58\pm2.16)\,10^{-3}$ & $10.734\pm30.496$ \\
 & Incorrect grades & 5 & $0.392\pm0.028$ & $73.051\pm10.517$ \\
\hline
\hline
\end{tabular}
\caption{Coefficient learning from 128 noisy training pairs and 128 validation pairs. Mean $\pm$ standard deviation over 20 seeds; all errors use exact held-out labels.}
\label{tab:ridge}
\end{table}

\begin{figure}[tbp]
\centering
\begin{tikzpicture}
\begin{groupplot}[group style={group size=3 by 1,horizontal sep=0.65cm},
width=0.29\textwidth,height=4.8cm,xmode=log,log basis x=2,ymode=log,
xmin=14,xmax=580,ymin=0.00001,ymax=10000,
xtick={16,64,256},ytick={0.0001,0.01,1,100,10000},
xlabel={Training pairs},tick label style={font=\scriptsize},
label style={font=\small},title style={font=\small},
grid=major,grid style={gray!20},
legend style={font=\scriptsize,draw=none,at={(0.5,-0.33)},anchor=north,legend columns=3}]
\nextgroupplot[title={Det. $2\times2$},ylabel={NMSE}]
\addplot+[blue!70!black,mark=*,mark size=1.5pt,thick] coordinates {(16,0.00243446299) (32,0.001259818625) (64,0.0006311129187) (128,0.0003463405161) (256,0.0001779928885) (512,0.0001139746323)};
\addplot+[orange!85!black,mark=square*,dashed,mark size=1.5pt,thick] coordinates {(16,0.05249328615) (32,0.00451731103) (64,0.001623179917) (128,0.0007916829629) (256,0.0003939826749) (512,0.0001988506209)};
\addplot+[purple!80!black,mark=triangle*,dotted,mark size=1.5pt,thick] coordinates {(16,0.1527201862) (32,0.01527066601) (64,0.005298612326) (128,0.002575271946) (256,0.001322032673) (512,0.0004592294329)};
\nextgroupplot[title={Det. $3\times3$}]
\addplot+[blue!70!black,mark=*,mark size=1.5pt,thick] coordinates {(16,0.5315131514) (32,0.1038092866) (64,0.01311560008) (128,0.003769723505) (256,0.001540655422) (512,0.0007331975502)};
\addplot+[orange!85!black,mark=square*,dashed,mark size=1.5pt,thick] coordinates {(16,0.9903346022) (32,0.8498308477) (64,0.6305960382) (128,0.2333451931) (256,0.02175191193) (512,0.005613560672)};
\addplot+[purple!80!black,mark=triangle*,dotted,mark size=1.5pt,thick] coordinates {(16,6.806229773) (32,7.21914123) (64,8.124512472) (128,7.847686653) (256,2.449943488) (512,1.037951946)};
\legend{Graded,Ordinary ($t=1$),Ordinary ($t=2$)}
\nextgroupplot[title={Cubic discr.}]
\addplot+[blue!70!black,mark=*,mark size=1.5pt,thick] coordinates {(16,0.008522911041) (32,0.00215432415) (64,0.001201918562) (128,0.0004374822442) (256,0.0002361465013) (512,0.000154766834)};
\addplot+[orange!85!black,mark=square*,dashed,mark size=1.5pt,thick] coordinates {(16,0.1527168002) (32,0.06422142492) (64,0.02198478012) (128,0.005166827984) (256,0.001509305916) (512,0.0006852435674)};
\addplot+[purple!80!black,mark=triangle*,dotted,mark size=1.5pt,thick] coordinates {(16,397.482483) (32,364.7553515) (64,173.8355861) (128,22.38624948) (256,5.776076015) (512,1.39489199)};
\end{groupplot}
\end{tikzpicture}
\vspace{1.0cm}
\caption{Sample-size comparison for coefficient learning. Curves show means over 20 seeds, with a fixed additional validation set of 128 pairs. The graded curves at $t=1$ and $t=2$ coincide by homogeneity. Seed-level variability is reported in Table~\ref{tab:ridge} and the saved results.}
\label{fig:learning}
\end{figure}
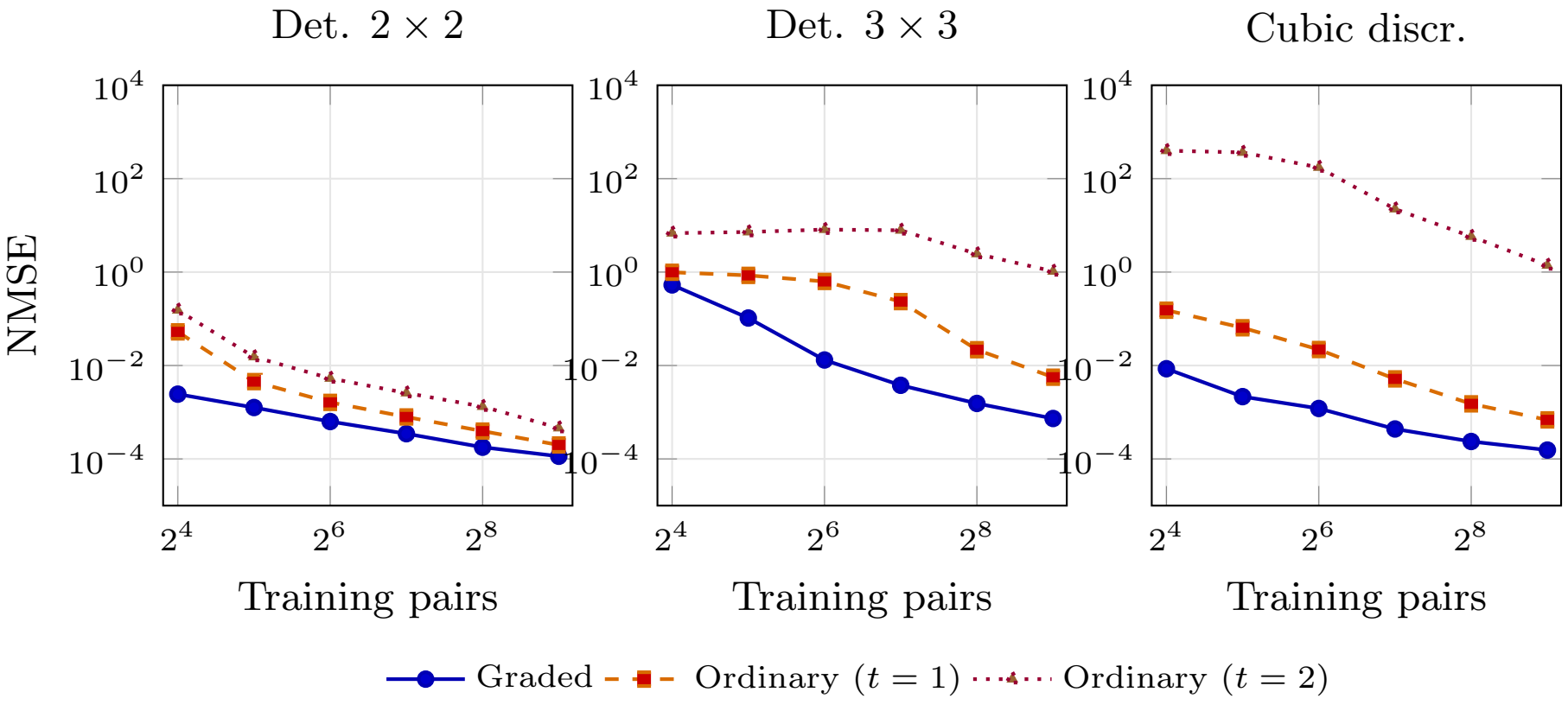

At $N=128$, the correctly graded coefficient model reduces mean
in-distribution NMSE on the $3\times3$ determinant from
$0.233$ to $0.00377$. The advantage persists under scaling:
the ordinary-degree baseline has mean NMSE $7.85$ at $t=2$,
whereas the graded model remains at $0.00377$.
The full polynomial baseline does not remove this gap.
The incorrect-grading controls fail despite having the same
coefficient counts as the graded models. Thus a small model alone
does not explain the result; the compatibility of its support
with the target is essential. These comparisons establish a benefit
from the supplied algebraic prior, not a distinction between two
parameterizations of the same graded polynomial space.

\subsection{Learning the Sigma--Pi factors}\label{sec:factorlearning}
We next train actual factorized layers, using ten new paired seeds
and $N=128,512$. For every admissible nondecreasing grade profile
whose sum is $D$ and whose length is one of the permitted ordinary
degrees, the graded model has two product units. Each linear factor
has trainable coefficients on coordinates of its assigned grade;
each product has a trainable outer coefficient. This gives widths
$4,10,10$ and stored parameter counts $16,72,42$ for the three
tasks. The ungraded Sigma--Pi baseline has exactly the same number
of products and factors per product, with each factor allowed to
use every input coordinate. Its counts are $36,280,106$.
A one-hidden-layer tanh network has $37,276,106$ parameters,
respectively, matching the ungraded baseline to within one hidden
unit. The polynomial comparisons above supply a further baseline
whose fit does not depend on finding a nonconvex optimum.

For the models in Table~\ref{tab:learned}, we divide
training and validation outputs by the clean training-target root
mean square used to define the synthetic noise level. This common
scalar uses no validation or test targets. For each of two random initializations, we initialize
the linear output coefficients by regularized least squares on
the initial product or hidden features. We then optimize all
parameters by L-BFGS-B \cite{zhu1997}, without box constraints,
for at most 500 iterations, using penalties $0$ and $10^{-4}$
on the squared parameter norm. The final candidate is selected
from these four fits by noisy validation error. The squared norm
acts on the stored factor coefficients; it is not invariant under
factor rescaling. Gradients were checked by finite differences
on separate implementation-check seeds. The validation rule is the one specified in
Section~\ref{sec:empiricalprotocol}.

\begin{table}[tbp]
\centering
\small
\setlength{\tabcolsep}{4pt}
\begin{tabular}{lrlrrr}
\hline
Task & $N$ & Model & Param. & NMSE, $t=1$ & NMSE, $t=2$ \\
\hline
Det. $2\times2$ & 128 & Graded $\Sigma\Pi$ & 16 & $(4.90\pm3.68)\,10^{-4}$ & $(4.90\pm3.68)\,10^{-4}$ \\
 &  & Ungraded $\Sigma\Pi$ & 36 & $(9.36\pm6.01)\,10^{-4}$ & $(1.93\pm1.86)\,10^{-3}$ \\
 &  & Tanh MLP & 37 & $0.013\pm0.006$ & $0.844\pm0.066$ \\
\hline
 & 512 & Graded $\Sigma\Pi$ & 16 & $(1.01\pm0.83)\,10^{-4}$ & $(1.01\pm0.83)\,10^{-4}$ \\
 &  & Ungraded $\Sigma\Pi$ & 36 & $(2.01\pm1.03)\,10^{-4}$ & $(6.50\pm5.42)\,10^{-4}$ \\
 &  & Tanh MLP & 37 & $(2.03\pm0.85)\,10^{-3}$ & $0.683\pm0.070$ \\
\hline
Det. $3\times3$ & 128 & Graded $\Sigma\Pi$ & 72 & $(3.34\pm1.45)\,10^{-3}$ & $(3.34\pm1.45)\,10^{-3}$ \\
 &  & Ungraded $\Sigma\Pi$ & 280 & $0.392\pm0.063$ & $16.675\pm10.720$ \\
 &  & Tanh MLP & 276 & $0.816\pm0.167$ & $0.999\pm0.001$ \\
\hline
 & 512 & Graded $\Sigma\Pi$ & 72 & $(6.18\pm2.10)\,10^{-4}$ & $(6.18\pm2.10)\,10^{-4}$ \\
 &  & Ungraded $\Sigma\Pi$ & 280 & $(5.20\pm0.80)\,10^{-3}$ & $0.514\pm0.333$ \\
 &  & Tanh MLP & 276 & $0.109\pm0.027$ & $0.996\pm0.001$ \\
\hline
Cubic discr. & 128 & Graded $\Sigma\Pi$ & 42 & $(4.33\pm2.01)\,10^{-4}$ & $(4.33\pm2.01)\,10^{-4}$ \\
 &  & Ungraded $\Sigma\Pi$ & 106 & $(2.83\pm0.91)\,10^{-3}$ & $1.416\pm1.759$ \\
 &  & Tanh MLP & 106 & $(8.84\pm2.71)\,10^{-3}$ & $0.881\pm0.036$ \\
\hline
 & 512 & Graded $\Sigma\Pi$ & 42 & $(1.70\pm0.84)\,10^{-4}$ & $(1.70\pm0.84)\,10^{-4}$ \\
 &  & Ungraded $\Sigma\Pi$ & 106 & $(6.50\pm2.22)\,10^{-4}$ & $0.376\pm0.362$ \\
 &  & Tanh MLP & 106 & $(3.17\pm1.10)\,10^{-3}$ & $0.821\pm0.049$ \\
\hline
\hline
\end{tabular}
\caption{Learning all factor coefficients. Mean $\pm$ standard deviation over ten paired seeds. Widths and product lengths match between Sigma--Pi models; MLP parameter counts match the ungraded layers.}
\label{tab:learned}
\end{table}

For the $3\times3$ determinant at $N=512$, the graded layer
has mean NMSE $0.00062$ on both scales. The ungraded layer
has mean NMSE $0.00520$ at $t=1$ and
$0.514$ at $t=2$, with 280 stored parameters
compared with 72 for the graded layer. Across the 720 optimization
candidates, 438 reached the iteration cap; this includes
106 of the 180 validation-selected fits. All finite
fits are retained in the comparison, including these incomplete
optimizations. The saved records include every termination status.

Because many candidates reached the iteration cap, we made a
post-run optimization-budget check on every selected $N=512$ model:
all three tasks, three architectures, and ten seeds. Each selected
fit was continued for up to 1500 additional iterations at its
selected penalty; the original or continued coefficients were
chosen by validation error alone. The primary results above remain
unchanged. The validation-selected mean NMSE values at $t=2$
after this check are, in task order,
$(0.00010106,0.00061801,0.00017042)$ for Graded $\Sigma\Pi$,
$(0.00064983,0.53091,0.42361)$ for Ungraded $\Sigma\Pi$,
$(0.61953,0.99542,0.76709)$ for Tanh MLP.
The advantage at the tested dilation persists under this larger
budget. This continuation check does not establish global
convergence or replace comparisons with other training methods.

The advantage over the ungraded factorized baseline is consistent
with the coefficient-learning experiment: enforcing the correct
interaction grades restricts estimation error and prevents
terms of other weighted degrees from dominating after dilation.
The small graded polynomial basis remains competitive with the
factorized layer. These experiments therefore support the grading
restriction and its compatibility with trainable Sigma--Pi factors;
they do not establish that factorization is more accurate than
direct coefficient estimation in these low-dimensional problems.
The remaining question is whether the advantage comes entirely
from enforcing the dilation law. The next comparison supplies
that same law to a neural model without polynomial factor constraints.

\subsection{A baseline with the same scaling information}\label{sec:extendedexperiments}
The radial construction in Section~\ref{sec:approximation}
provides a direct control for the scaling information. Here we
use a maximum-based homogeneous radius in place of the smooth
radius in \eqref{eq:radius}; both give invariant normalized inputs.
For the determinant and discriminant targets, define
\begin{equation}\label{eq:wrappedbaseline}
 r_\infty(x)=\max_i |x_i|^{1/q_i},\qquad
 F_h(x)=r_\infty(x)^D
 h\bigl(x_i/r_\infty(x)^{q_i}\bigr),\quad x\ne0,
\end{equation}
and $F_h(0)=0$. Here $h$ is a one-hidden-layer tanh network.
The normalized input is invariant and the radial factor has
degree $D$, so $F_h$ has exactly the same dilation law as the
graded polynomial layer. It is continuous at zero because $h$
is bounded on the normalized compact set and $D>0$.
This weighted wrapper follows the normalization principle of
\cite{herbreteau2023,saied2026}; it need not be polynomial in $x$.

Ten independent paired seeds and $N=512$ compare the same graded
and ungraded Sigma--Pi layers, ordinary tanh MLP, and graded
ridge model with the wrapped MLP. The ordinary and wrapped MLPs
have identical parameter counts, matching the ungraded factors
as in Section~\ref{sec:factorlearning}. The wrapped baseline
therefore receives the grades and output degree, with at least
as many parameters as the graded factorized model, but no target
factors or coefficient values.

This comparison uses the two initializations, penalties $0$ and
$10^{-4}$, and joint L-BFGS-B fitting specified above, with a
common budget of 2000 iterations per candidate. The initial
least-squares output fit includes the radial multiplier for the
wrapped model. Graded ridge uses the same eight-penalty selection
and training-only column scaling as Section~\ref{sec:coefficientlearning}.
The seed set and budget differ from Table~\ref{tab:learned};
comparisons within each table are paired, while the two tables
are not pooled into a single estimate.

\begin{table}[tbp]
\centering\scriptsize\setlength{\tabcolsep}{2.5pt}
\begin{tabular}{llrrrr}
\hline
Task & Model & Param. & Original & $t=2$ & Coordinate shift\\
\hline
Det. $2\times2$ & Graded $\Sigma\Pi$ & 16 & $(0.07\pm0.04)\,10^{-3}$ & $(0.07\pm0.04)\,10^{-3}$ & $(0.08\pm0.05)\,10^{-3}$ \\
 & Ungraded $\Sigma\Pi$ & 36 & $(0.19\pm0.07)\,10^{-3}$ & $(0.80\pm0.89)\,10^{-3}$ & $(0.77\pm0.82)\,10^{-3}$ \\
 & Tanh MLP & 37 & $(1.33\pm0.29)\,10^{-3}$ & $0.607\pm0.071$ & $0.012\pm0.007$ \\
 & Wrapped MLP & 37 & $(1.29\pm0.38)\,10^{-3}$ & $(1.29\pm0.38)\,10^{-3}$ & $(2.89\pm1.60)\,10^{-3}$ \\
 & Graded ridge & 4 & $(0.09\pm0.06)\,10^{-3}$ & $(0.09\pm0.06)\,10^{-3}$ & $(0.10\pm0.06)\,10^{-3}$ \\
\hline
Det. $3\times3$ & Graded $\Sigma\Pi$ & 72 & $(0.59\pm0.22)\,10^{-3}$ & $(0.59\pm0.22)\,10^{-3}$ & $(0.76\pm0.30)\,10^{-3}$ \\
 & Ungraded $\Sigma\Pi$ & 280 & $(5.34\pm1.01)\,10^{-3}$ & $0.813\pm0.725$ & $0.031\pm0.016$ \\
 & Tanh MLP & 276 & $0.064\pm0.016$ & $0.994\pm0.001$ & $0.254\pm0.069$ \\
 & Wrapped MLP & 276 & $0.061\pm0.014$ & $0.061\pm0.014$ & $0.187\pm0.063$ \\
 & Graded ridge & 31 & $(0.68\pm0.21)\,10^{-3}$ & $(0.68\pm0.21)\,10^{-3}$ & $(1.02\pm0.32)\,10^{-3}$ \\
\hline
Cubic discr. & Graded $\Sigma\Pi$ & 42 & $(0.12\pm0.09)\,10^{-3}$ & $(0.12\pm0.09)\,10^{-3}$ & $(0.02\pm0.03)\,10^{-3}$ \\
 & Ungraded $\Sigma\Pi$ & 106 & $(0.55\pm0.15)\,10^{-3}$ & $1.070\pm1.981$ & $(2.94\pm5.02)\,10^{-3}$ \\
 & Tanh MLP & 106 & $(1.41\pm0.41)\,10^{-3}$ & $0.756\pm0.080$ & $0.039\pm0.057$ \\
 & Wrapped MLP & 106 & $(1.30\pm0.34)\,10^{-3}$ & $(1.30\pm0.34)\,10^{-3}$ & $(0.39\pm0.15)\,10^{-3}$ \\
 & Graded ridge & 5 & $(0.10\pm0.08)\,10^{-3}$ & $(0.10\pm0.08)\,10^{-3}$ & $(0.01\pm0.01)\,10^{-3}$ \\
\hline
\end{tabular}
\caption{Comparisons with the same scaling information, $N=512$.
NMSE mean $\pm$ standard deviation over ten paired seeds.
The coordinate shift is specified in the protocol above.}
\label{tab:symmetry}
\end{table}

The wrapped MLP removes the ordinary MLP's scale failure:
its error is identical before and after common dilation. It does
not remove the estimation gap. For the determinant of order three,
the mean original-distribution errors are $0.00059$ for
graded Sigma--Pi and $0.0610$ for the wrapped MLP;
after the coordinate shift they are $0.00076$ and
$0.187$. A paired seed bootstrap with 10000
resamples gives a 95\% interval $[0.0531,0.0690]$ for wrapped
minus graded NMSE on the original distribution. This comparison
isolates an advantage beyond exact dilation equivariance under
the stated architecture and training budget. The graded ridge
baseline remains competitive, so these small examples still do
not establish a general advantage of factorization over a suitable
coefficient basis.

Of 480 neural candidates, 214 reached the 2000-iteration
limit, including 69 of the 120 selected fits.
No finite fit is omitted. To assess this limitation, every selected
neural model was continued for up to 4000 additional iterations
at its selected penalty; original versus continued parameters
were chosen by validation alone. For the determinant of order three, validation-selected mean original-distribution NMSE becomes $0.00059$ for graded Sigma--Pi, $0.0459$ for the wrapped MLP, and $0.0529$ for the ordinary MLP. The same ordering of graded Sigma--Pi versus wrapped MLP persists on all three tasks. Of the 120 continuation fits, 42 again reach their iteration limit.
This post-design check tests sensitivity to the budget, not global
convergence or optimality of the chosen MLP architecture.

\subsection{Bilinear learning as dimension grows}\label{sec:bilinearlearning}
The small-task graded basis is competitive with learned factors.
To test when low product width matters, we use a family whose
full coefficient count grows quadratically with dimension while
the true factor count grows linearly. By
Theorem~\ref{thm:gradedwidth}, its exact graded width is the rank
of its cross-grade coefficient matrix. Consider
$g(u,v)=u^{\mathsf T}Cv$, with $u,v\in\R^m$ of
grades one and three, respectively. For $m=8,16,32,64$, each
of eight seeds generates independent orthogonal left and right
singular vectors, with nonzero singular values $1$ and $1/2$.
The input dimension is $2m$, and $N=8m$ or $16m$. The
training sets are nested within each seed and dimension.

All three models know the allowed bilinear monomials. Dense graded
ridge estimates all $m^2$ coefficients. A rank-aware baseline
truncates each ridge candidate to rank two and selects the penalty
\emph{after} truncation by validation. Graded Sigma--Pi directly
fits $C=UV^{\mathsf T}$ with two columns in each factor. The
last two methods are both given the correct rank; this experiment
does not infer it. Factor training uses moment and unregularized-ridge
SVD initializations, penalties $0,10^{-4},10^{-2}$, and up to
2000 L-BFGS-B iterations for each of six candidates. This is
standard low-rank factor fitting, not a proposed new optimizer.

\begin{table}[tbp]
\centering\footnotesize\setlength{\tabcolsep}{3pt}
\begin{tabular}{rrccc}
\hline
$d$ & $N$ & Graded ridge & Rank-two ridge & Graded $\Sigma\Pi$\\
\hline
16 & 64 & $0.090\pm0.031$ & $0.045\pm0.020$ & $0.014\pm0.013$ \\
16 & 128 & $(9.73\pm2.50)\,10^{-3}$ & $(4.06\pm0.68)\,10^{-3}$ & $(3.01\pm1.03)\,10^{-3}$ \\
32 & 128 & $0.511\pm0.069$ & $0.360\pm0.088$ & $0.011\pm0.004$ \\
32 & 256 & $0.101\pm0.011$ & $0.032\pm0.004$ & $(3.08\pm1.07)\,10^{-3}$ \\
64 & 256 & $0.759\pm0.028$ & $0.647\pm0.048$ & $0.012\pm0.002$ \\
64 & 512 & $0.513\pm0.029$ & $0.302\pm0.036$ & $(3.77\pm0.60)\,10^{-3}$ \\
128 & 512 & $0.879\pm0.008$ & $0.815\pm0.016$ & $0.013\pm0.002$ \\
128 & 1024 & $0.753\pm0.015$ & $0.591\pm0.014$ & $(3.58\pm0.62)\,10^{-3}$ \\
\hline
\end{tabular}
\caption{Bilinear learning with a correct rank-two prior. Original-
distribution NMSE mean $\pm$ standard deviation over eight paired
seeds. All three methods preserve the same scaling law.}
\label{tab:large}
\end{table}

At 128 inputs and $N=1024$, the mean errors are $0.753$,
$0.591$, and $0.00358$ for dense ridge,
truncated ridge, and fitted factors, respectively. The paired
95\% bootstrap interval for truncated ridge minus fitted-factor
NMSE is $[0.5789,0.5981]$. After the coordinate shift, the
corresponding errors are $0.74831$, $0.59055$, $0.00367$. All 432 factor-fitting
candidates terminated without reaching the iteration cap.
These results distinguish fitting a low-rank model to observations
from truncating an underdetermined full coefficient estimate.
The benefit is conditional on the low-rank target family and is
consistent with established polynomial-network factorization
\cite{blondel2016}.

At the largest dimension, factor storage is 256 entries versus
4096 coefficients for the full bilinear matrix, a factor of 16.
This is deployed-model storage: one initialization explicitly
uses dense ridge, so no training-memory saving is claimed.
After training finished, we timed the same learned function both
as a factor product and as its precomputed dense matrix, using
4096 inputs, three warmups, and fifteen repetitions. At 128
inputs the median times across eight models were $0.619$
and $1.665$ milliseconds per batch, respectively.
These CPU measurements are implementation-specific and do not
establish a universal hardware speedup or faster training.

\subsection{Compressing a fitted graded quadratic}\label{sec:fittedcompression}
The preceding comparisons concern estimation of a predictor from
samples. We now evaluate the allocation in
Theorem~\ref{thm:allocation}: first after fitting coefficients from
noisy data, then on prescribed matrices to isolate approximation
from estimation. For the fitted case, we use 12 coordinates,
four at each grade $1,2,3$, and weighted output degree four.
In the decomposition \eqref{eq:quadblocks}, the cross-grade matrix
has singular values $(4,3,2,1)$, and the midpoint matrix has
eigenvalues $(6,2,-1,-1/2)$. We independently randomize the relevant
orthogonal bases in 20 trials. The asymmetric midpoint spectra
make the graded and unrestricted approximation problems distinct.
For each trial, the full graded coefficients are fitted from 512
noisy observations using the same ridge-selection protocol, with
128 validation and 4096 exact test points. We compress the fitted
matrix at widths $R=1,\ldots,6$ using the optimal graded allocation
and the unrestricted spectral truncation.

The coefficient error is measured against the fitted matrix;
prediction error is measured against the exact generating target.
Thus this comparison includes estimation error before compression.
Each graded product stores eight factor coefficients, compared
with 24 for an unrestricted product, with outer scalars absorbed
into one factor. Equal widths therefore differ by a factor of
three in stored factor coefficients.

\begin{table}[tbp]
\centering
\small
\setlength{\tabcolsep}{4pt}
\begin{tabular}{rlrrr}
\hline
$R$ & Compression & Rel. matrix error & NMSE, $t=1$ & NMSE, $t=2$ \\
\hline
1 & Graded & $0.344\pm0.005$ & $0.296\pm0.016$ & $0.296\pm0.016$ \\
 & Unrestricted & $0.289\pm0.005$ & $0.272\pm0.016$ & $0.551\pm0.037$ \\
\hline
2 & Graded & $0.200\pm0.004$ & $0.174\pm0.012$ & $0.174\pm0.012$ \\
 & Unrestricted & $0.177\pm0.003$ & $0.161\pm0.009$ & $0.409\pm0.126$ \\
\hline
3 & Graded & $0.120\pm0.003$ & $0.105\pm0.008$ & $0.105\pm0.008$ \\
 & Unrestricted & $0.088\pm0.002$ & $0.073\pm0.005$ & $0.242\pm0.048$ \\
\hline
4 & Graded & $0.045\pm0.003$ & $0.039\pm0.003$ & $0.039\pm0.003$ \\
 & Unrestricted & $0.031\pm0.002$ & $0.026\pm0.002$ & $0.082\pm0.010$ \\
\hline
5 & Graded & $(8.80\pm0.87)\,10^{-3}$ & $(8.26\pm0.45)\,10^{-3}$ & $(8.26\pm0.45)\,10^{-3}$ \\
 & Unrestricted & $(8.55\pm0.79)\,10^{-3}$ & $(7.39\pm0.97)\,10^{-3}$ & $0.014\pm0.006$ \\
\hline
6 & Graded & $<10^{-28}$ & $(5.71\pm2.27)\,10^{-4}$ & $(5.71\pm2.27)\,10^{-4}$ \\
 & Unrestricted & $<10^{-28}$ & $(5.71\pm2.27)\,10^{-4}$ & $(5.71\pm2.27)\,10^{-4}$ \\
\hline
\hline
\end{tabular}
\caption{Compression after learning the full graded quadratic. Relative matrix error is $\|\widehat A-B\|_F^2/\|\widehat A\|_F^2$; prediction NMSE uses the exact target. Means $\pm$ standard deviations over 20 trials.}
\label{tab:compressionexperiment}
\end{table}

At width three, unrestricted compression has the lower mean
in-distribution prediction error, $0.0732$ versus $0.1049$.
After the dilation $t=2$, its error rises to $0.2425$, while
the graded error stays at $0.1049$. At width six, both methods
recover the fitted quadratic and have mean NMSE $0.000571$.
The experiment demonstrates the relevant tradeoff: unrestricted
compression can be better on the original distribution, whereas
graded compression preserves the algebraic scaling law with fewer
stored coefficients. The coefficient comparison agrees with
Theorem~\ref{thm:sharpcomparison}, but the observed prediction
errors are not consequences of its Frobenius optimality alone.

\subsection{Compression across spectra and input distributions}\label{sec:spectralexperiments}
To isolate approximation from estimation, a separate sweep starts
from known quadratic matrices. The grade multiplicity is
$m=4,8,16$, with ten orthogonal orientations per size and family.
For grades $(1^m,2^m,3^m)$ and $D=4$, cross singular values
normally decrease linearly from 4 to 1. Midpoint eigenvalues are
zero (cross-only), paired $\pm$ magnitudes decreasing from 5 to
$1/2$ (balanced), positive values from 6 to $1/2$ (positive),
or positive values from 6 to 2 and negative magnitudes from 1
to $1/4$ (asymmetric). The geometric family uses cross singular
values $4(0.65)^j$ and midpoint lists $6(0.6)^j$ and
$0.7(0.4)^j$, starting at $j=0$. The sharpness family has all
cross singular values 2 and midpoint eigenvalues $\sqrt2$.
A seventh family uses grades $(1^m,\ldots,5^m)$, $D=6$, two
complementary pairs with singular lists scaled by 1 and $1/2$,
and the asymmetric midpoint spectrum.

All widths from zero through exact width are evaluated: 210
target matrices and 7140 compressed matrices in total. Coefficient
ratios exclude cases where unrestricted error is below
$10^{-12}\|A\|_F^2$. Spectral ties use cross-grade components
before midpoint components and prefixes within each block.
Normalized gains equal to twelve decimal places are treated as
ties to suppress eigensolver roundoff. This deterministic rule
was clarified after an initial sweep, whose records are retained;
it is not selected by prediction error.

Prediction NMSE is computed exactly from \eqref{eq:fourthmoment}
for independent variance-one uniform and Gaussian inputs, and
for Gaussian inputs with coordinate standard deviations ranging
geometrically from $1/2$ to 2. We also apply $t=2$ weighted
dilation to each distribution. These are population risks, not
finite-test estimates. Their variation across orientations should
not be interpreted as sampling uncertainty.

\begin{table}[tbp]
\centering\scriptsize\setlength{\tabcolsep}{4pt}
\begin{tabular}{lrrrrr}
\hline
 & Max. coefficient & \multicolumn{2}{c}{Gaussian NMSE}
 & \multicolumn{2}{c}{Anisotropic NMSE}\\
Family & error ratio & Graded & Free & Graded & Free\\
\hline
Cross only & 1.000 & $<10^{-25}$ & $<10^{-25}$ & $<10^{-25}$ & $<10^{-25}$ \\
Balanced & 1.000 & $0.04715$ & $0.04715$ & $0.04774$ & $0.04774$ \\
Positive & 1.933 & $0.03213$ & $0.09908$ & $0.03217$ & $0.18026$ \\
Asymmetric & 1.600 & $0.02188$ & $0.02132$ & $0.02186$ & $0.04791$ \\
Geometric & 1.897 & $0.00009$ & $0.00009$ & $0.00008$ & $0.00019$ \\
Sharp & 2.000 & $0.90000$ & $0.45000$ & $0.90082$ & $0.98408$ \\
Two pairs & 1.429 & $0.04580$ & $0.04595$ & $0.04560$ & $0.08968$ \\
\hline
\end{tabular}
\caption{Compression sweep. The ratio is the largest
$E_R^{\mathrm{gr}}/E_R^{\mathrm{free}}$ over all tested sizes,
orientations, and nonzero-error widths. Prediction columns are
means over ten orientations at $m=16$, $R=16$, and $t=1$;
the two-pair family has 80 coordinates, the others 48.}
\label{tab:spectra}
\end{table}

The coefficient comparison attains two in the sharpness family,
equals one in the cross-only and balanced families, and remains
between these limits elsewhere. Prediction rankings need not
follow coefficient rankings. In the positive-midpoint family at
the displayed width, graded compression has Gaussian NMSE
$0.0321$ versus $0.0991$ for unrestricted compression,
despite its coefficient constraint. The trace term explains why
a coefficient-optimal unrestricted approximation can predict worse.
Conversely, in the sharpness family the stated tie rule gives
Gaussian NMSE $0.900$ versus $0.450$. A different coefficient-
optimal graded tie choice can have a different prediction risk;
the theorem does not prescribe a risk-optimal tie.

Under variance-one uniform inputs, one tested prediction-error
ratio exceeds two ($2.020$), although every coefficient
ratio obeys the theorem. This makes the distinction between the
two metrics concrete. Dilation preserves graded prediction NMSE
exactly, whereas unrestricted approximants can acquire components
of other weighted degrees. Neither this identity nor the sharp
coefficient bound guarantees a favorable comparison under every
coordinate or distribution shift.

Together with Table~\ref{tab:compressionexperiment}, these results
distinguish estimation error from the approximation cost of the
grade constraint. The spectral sweep tests the coefficient
comparison directly; the prediction columns test its interpretation
through \eqref{eq:fourthmoment}. Neither comparison is an evaluation
of a trained transformer stack or of the coordinate-pruning bounds.

\subsection{Structural misspecification and scope}\label{sec:empiricallimits}
The two structural restrictions tested above can fail independently:
the grading can exclude a needed interaction, and the width can
exclude a needed rank. The following controls quantify both costs.

To test a misspecified grading, we replace the first target by
$x_1x_4-x_2x_3+0.25x_1^2$ while retaining the original grade tuple
and output degree four. The added term has weighted degree two.
At $N=512$, over 20 seeds, the graded coefficient model has
in-distribution NMSE $0.0324\pm0.0008$, compared with
$0.000239\pm0.000090$ for the ordinary-degree baseline.
This reversal is a substantive limitation: exact grade constraints
can impose persistent bias when the assumed algebraic law is wrong.

To test the rank assumption, an additional control uses $m=16$,
$N=256$, and full-rank $C$ with equal singular values and the
same Frobenius norm. Mean NMSE is $0.101$ for dense
ridge, $0.895$ for rank-two truncation, and
$1.120$ for rank-two factor fitting. The reversal
shows that the parameter saving is useful only when the supplied
low-rank prior adequately describes the target.
For this control the best rank-two matrix already has population
NMSE $14/16=0.875$ under the specified independent uniform inputs;
the large error is therefore not solely an optimization artifact.

The conclusions of the algebraic experiments concern these layers,
input distributions, noise level, and optimization budgets. The wrapped MLP controls
scaling information but does not exhaust neural architectures or
optimizers. Rank-two truncation is a rank-aware baseline, not a
comparison with every matrix-sensing method. The bilinear gains
use a known low-rank mechanism within the graded architecture;
the sharp coefficient theorem concerns the distinct competition
between complementary-grade and midpoint components for width.

The transformer construction and the arbitrary-order pruning and
fixed-feature statistical bounds establish mathematical properties
beyond these tested layers. The experiments neither evaluate a
complete transformer nor discover grades or ranks, and they do
not supply a higher-degree spectral allocation rule. The reported
warm CPU inference timings describe one implementation; no general
training-memory or hardware-speed advantage is inferred.

\subsection{Dimensionally graded learning on experimental pressure-drop data}\label{sec:pressureexperiments}
We now test externally motivated grading on measured targets. The
pressure-drop worksheet of
Al-Dogail and Gajbhiye's supplementary dataset \cite{aldogaildata2021},
with experimental context in \cite{aldogailflow2021}, contains 1170
observations from five air--liquid systems (234 per system) in a fixed
horizontal pipe. The input is $x=(\rho,\mu,\sigma,v_l,v_g)$, consisting
of liquid density, dynamic viscosity, surface tension, and liquid and
gas superficial velocities; the response $y=\Delta P$ is the measured
pressure difference across a seven-foot pipe section. Inputs and responses are complete, with distinct input vectors.
We retain signed measurements (128 negative and three zero), omit the
incomplete flow-pattern variable, and use system identity only for partitioning.

\paragraph{Grading and models.}
For a physical quantity of dimension $M^aL^bT^c$, change the base
units from $(U_M,U_L,U_T)$ to $(t^{-1}U_M,U_L,tU_T)$, $t>0$.
The numerical value then scales by $t^{a-c}$. The dimensions of
$\rho,\mu,\sigma,v_l,v_g$ are respectively
$ML^{-3},ML^{-1}T^{-1},MT^{-2},LT^{-1},LT^{-1}$, and
$\Delta P$ has dimension $ML^{-1}T^{-2}$. Thus
\begin{equation}\label{eq:pressuregrades}
 \mathbf q=(1,2,3,1,1),\qquad D=3,\qquad
 \delta_t x=(t\rho,t^2\mu,t^3\sigma,tv_l,tv_g).
\end{equation}
The fixed pipe diameter $d_p$ has grade zero under this subgroup.
For example, $\rho v_l^2$, $\rho v_lv_g$, $\rho v_g^2$,
$\mu v_l/d_p$, $\mu v_g/d_p$, and $\sigma/d_p$ have the
pressure dimension and weighted degree three. The grading is induced by a selected one-parameter subgroup of physical
unit transformations rather than full dimensional consistency.
Coordinates of the same grade may have different physical dimensions.
Omitted quantities, including gas properties and gravity, need not remain
invariant under the selected transformation. Consequently, exact weighted
homogeneity of the reduced physical mapping is not assumed; instead, the
grading provides a physically motivated structural prior for estimation.

All measurements are converted to SI units. Write $z_i=x_i/s_i$
and $\widetilde y=y/s_y$, where $s_i$ and $s_y$ are the positive
root mean squares computed on the training set alone. This diagonal
scaling commutes with dilation. With $z_{(1)}=(z_1,z_4,z_5)^{\mathsf T}$,
the graded layer for the normalized response is
\begin{equation}\label{eq:pressurelayer}
 f_\theta(z)=\sum_{r=1}^{3} a_r\prod_{k=1}^{3}
 (w_{rk}^{\mathsf T}z_{(1)})
 +\beta(u^{\mathsf T}z_{(1)})(b z_2)+\gamma z_3,
\end{equation}
where $w_{rk},u\in\R^3$ and the other coefficients are scalars.
Its product width is five and its maximum product order is three, with
profiles $(1,1,1)$, $(1,2)$, and $(3)$ comprising three, one, and one
product units, respectively; constant padding is understood. The
architecture stores $3(3\cdot3+1)+(3+1+1)+1=36$ trainable scalar
parameters. All terms have weighted degree three, ensuring exact
weighted homogeneity. This parameter count includes multiplicative
rescaling redundancies and represents stored model size rather than
the intrinsic dimension of the resulting polynomial class.

The two neural controls are a single-hidden-layer tanh MLP with five
hidden units and its scaling-aware wrapped version defined in
Equation~\eqref{eq:wrappedbaseline}, with the same prescribed grades
and output degree supplied to the latter. Each stores 36 trainable
scalars, matching the graded Sigma--Pi architecture. The wrapped model
provides a control for exact weighted homogeneity without imposing
polynomial factorization constraints.

A further diagnostic is ridge regression on the complete
weighted-degree-three polynomial basis, consisting of ten cubic
monomials on the grade-one coordinates, three bilinear monomials of
grades one and two, and the grade-three coordinate. The resulting model
has 14 trainable coefficients, with monomial columns scaled using
training data alone and no additional intercept. This coefficient-space
control helps distinguish restrictions arising from the graded
polynomial representation from those associated with factor learning.
It is not parameter-matched, and equal stored parameter counts among
the neural architectures do not imply equal representational capacity
or regularization.

\paragraph{Protocol.}
Unlike the preceding controlled experiments, the targets here are
observed measurements; no synthetic noise is added. Input and response
RMS scales are computed exclusively from the corresponding training
partition, without mean-centering, and remain fixed during validation
and testing.

In the first regime, ten paired seeds (42--51) divide each fluid system
into 164 training, 35 validation, and 35 test observations, giving
820/175/175 observations overall. All models use identical partitions.
Hyperparameters and initialization candidates are selected by validation
MSE, and the selected predictors are evaluated on the held-out test
observations without further refitting.

The neural models minimize normalized training MSE with squared
Euclidean parameter regularization using L-BFGS-B, with a common cap
of 2000 iterations, two initialization candidates, function tolerance
of $10^{-12}$, gradient tolerance of $10^{-8}$, and at most 40 line-search
steps. Regularization candidates are $0$, $10^{-4}$, and $10^{-2}$.
Linear output coefficients are initialized by regularized least squares
with a fixed penalty of $10^{-6}$ in the unnormalized least-squares
objective, including the radial multiplier for the wrapped model.
Graded ridge regression uses penalties of $0$, $10^{-8}$, $10^{-6}$,
$10^{-4}$, $10^{-2}$, and $1$.

In the second regime, one complete fluid system is held out at a time,
providing 234 test observations. Inner leave-one-system-out validation
over the four remaining systems selects the regularization penalty and,
for neural models, the initialization candidate by minimizing mean
validation NMSE. Each inner fit uses 702 training and 234 validation
observations, with normalization constants recomputed independently.
The selected configuration is subsequently refit on all 936 development
observations using newly computed training scales before evaluation on
the untouched outer system.

The initial grouped protocol uses initialization seeds 4200 and 4201.
No outer test measurements are used for normalization, fitting, or model
selection. Performance is summarized by arithmetic means and sample
standard deviations of held-out NMSE across splits or systems, as
appropriate. Matching parameter counts and optimization settings
controls stored model size and optimization budgets, but does not
guarantee identical computational costs, effective regularization, or
global optimality.

\begin{table}[tbp]
\centering\small\setlength{\tabcolsep}{4pt}
\begin{tabular}{lrrr}
\hline
Model & Param. & Within system & Unseen system \\
\hline
Graded $\Sigma\Pi$ & 36 & $0.03061\pm0.00357$ & $0.06339\pm0.01833$ \\
Wrapped MLP & 36 & $0.01280\pm0.00170$ & $0.11069\pm0.11627$ \\
Tanh MLP & 36 & $0.01192\pm0.00164$ & $0.11014\pm0.06784$ \\
Graded ridge & 14 & $0.03067\pm0.00358$ & $0.07178\pm0.02105$ \\
\hline
\end{tabular}
\caption{Pressure-drop prediction at 2000 iterations and two starts.
NMSE mean $\pm$ sample standard deviation over ten paired within-system
splits or five held-out fluid systems. The regimes are not pooled.}
\label{tab:pressuremain}
\end{table}

\paragraph{Within-system prediction and the polynomial control.}
Table~\ref{tab:pressuremain} shows a reversal of the estimation
advantage observed in the preceding algebraic tasks. Both MLPs achieve
lower test NMSE than the graded layer on all ten paired splits. The
corresponding mean RMSEs are 1893, 1223, 1181, and 1895 Pa for graded
$\Sigma\Pi$, wrapped MLP, ordinary MLP, and graded ridge, respectively.

The factorized and coefficient-space predictors have nearly identical
mean test NMSE. Since every admissible factorized predictor belongs to
the complete weighted-degree-three polynomial space, the unregularized
least-squares minimum over its 14 monomials provides a lower bound on
the factorized training error. In each split, the corresponding training
design matrix has full column rank, and the best observed unregularized
factorized training MSE exceeds this least-squares minimum by at most
$1.59\times10^{-10}$ in normalized MSE.

These findings suggest that the within-system prediction deficit is
primarily attributable to the restricted polynomial representation rather
than a failure to learn its factors at the prescribed width. Enlarging
the product width alone cannot lower the full polynomial least-squares
bound, although it may alter effective regularization and predictive
generalization. This numerical agreement does not establish universal
representational equivalence or global optimization convergence for
arbitrary targets.

Selected fits report successful optimizer termination in 9/10, 0/10,
and 4/10 cases for the graded layer, wrapped MLP, and ordinary MLP,
respectively. The reported split standard deviations are descriptive
because the repeated test partitions overlap.

\paragraph{Transfer to unseen fluid systems.}
In contrast to within-system prediction, the graded layer achieves the
lowest mean NMSE under leave-one-fluid-system-out validation at the
original optimization budget (Table~\ref{tab:pressuremain}). It
outperforms the ordinary MLP on all five held-out systems and the
scaling-aware wrapped MLP on four. The corresponding reductions in
mean NMSE are 42.45\% and 42.73\%, respectively. Relative to graded
ridge, the factorized layer achieves an 11.69\% reduction in mean NMSE,
although it has smaller errors on only two systems.

The two evaluation regimes reveal an interpolation--transfer trade-off.
Under the original common optimization budget, the ratios of mean
unseen-system NMSE to mean within-system NMSE are 2.07, 8.65, 9.24,
and 2.34 for graded $\Sigma\Pi$, wrapped MLP, ordinary MLP, and graded
ridge, respectively. These descriptive ratios suggest that the
restricted graded polynomial representation may provide a beneficial
inductive bias under changes in fluid-system characteristics, despite
its lower predictive flexibility within known systems.

The improvement over the ordinary MLP is consistent across all five
systems. However, the wrapped MLP reaches the iteration cap on the
glycerin system, whose relatively large prediction error substantially
influences its overall mean. Consequently, attribution of the observed
transfer advantage to polynomial structure beyond exact scaling alone
requires qualification and motivates the optimization sensitivity
analysis below.

The comparison with graded ridge also remains inconclusive regarding
the isolated benefit of factor learning, since the two parameterizations
induce different regularization geometries. With only five distinct
fluid-property combinations, these findings provide preliminary empirical
evidence of cross-system generalization rather than a universal
generalization guarantee.

\paragraph{Optimization sensitivity.}
To assess sensitivity to optimization budgets and initialization, we
repeat the nested selection procedure using common iteration caps of
2000 and 4000 and initialization pools of two and four, with the latter
adding seeds 4202 and 4203. Each of the 720 inner neural optimization
trajectories runs to successful termination, another stopping condition,
or the 4000-iteration cap, retaining the checkpoint at 2000 iterations
when reached. Model selection is performed independently at each budget
using inner-validation NMSE. The selected configurations are refit on
the development systems, with identical configurations reusing
optimization trajectories where applicable. Graded ridge remains
unchanged, and all four settings are reported without outer-test-based
selection.

\begin{table}[tbp]
\centering\small\setlength{\tabcolsep}{3pt}
\begin{tabular}{rrlll}
\hline
Cap & Starts & Graded $\Sigma\Pi$ & Wrapped MLP & Tanh MLP \\
\hline
2000 & 2 & $0.06339\pm0.01833$ & $0.11069\pm0.11627$ & $0.11014\pm0.06784$ \\
2000 & 4 & $0.06339\pm0.01833$ & $0.11069\pm0.11627$ & $0.11001\pm0.06755$ \\
4000 & 2 & $0.06339\pm0.01833$ & $0.10164\pm0.11105$ & $0.11014\pm0.06784$ \\
4000 & 4 & $0.06339\pm0.01833$ & $0.10164\pm0.11105$ & $0.11014\pm0.06784$ \\
\hline
\end{tabular}
\caption{Post-run optimization sensitivity on the same five outer
systems. Entries are mean NMSE $\pm$ sample standard deviation.
Graded ridge is unchanged at $0.07178\pm0.02105$.}
\label{tab:pressuresensitivity}
\end{table}

\begin{table}[tbp]
\centering\small\setlength{\tabcolsep}{4pt}
\begin{tabular}{lrrrr}
\hline
Held-out system (air--liquid) & Graded $\Sigma\Pi$ & Wrapped & Tanh MLP & Ridge \\
\hline
0.5\% surfactant & 0.063056 & 0.047190 & 0.225921 & 0.056857 \\
25\% CaBr$_2$--0.004\% surfactant & 0.042342 & 0.046886 & 0.054225 & 0.092334 \\
30\% glycerin & 0.063201 & 0.300086 & 0.102121 & 0.093669 \\
75\% CaBr$_2$--0.02\% surfactant & 0.092441 & 0.056447 & 0.099534 & 0.069632 \\
Water & 0.055891 & 0.057575 & 0.068912 & 0.046409 \\
\hline
Mean & 0.063386 & 0.101637 & 0.110143 & 0.071780 \\
\hline
\end{tabular}
\caption{System-wise test NMSE with 4000 iterations and four starts,
with the unchanged coefficient-space reference. All five systems
remain in the primary comparison.}
\label{tab:pressuresystems}
\end{table}

The graded layer retains the lowest mean cross-system NMSE under all
four configurations (Table~\ref{tab:pressuresensitivity}), with
unchanged selected hyperparameters, initialization candidates, and
predictions. Under the expanded budget, all five final graded fits
terminate successfully within 140--214 iterations. This demonstrates
stability under the tested optimization settings, although matching
iteration budgets does not imply identical computational costs, and
successful termination does not establish global optimality.

At 4000 iterations and four initialization candidates
(Table~\ref{tab:pressuresystems}), the graded layer achieves reductions
in mean NMSE of 42.45\% and 37.63\% relative to the ordinary and wrapped
MLPs, with smaller errors on five and three held-out systems,
respectively. The improvement over the ordinary MLP persists across all
four optimization configurations.

The wrapped MLP improves with the expanded optimization budget but still
reaches the iteration cap on the glycerin system. Its median system NMSE
is smaller than that of the graded layer (0.056447 versus 0.063056).
Omitting glycerin solely as an influence diagnostic gives mean NMSE
values of 0.052025 for the wrapped model and 0.063432 for the graded
layer. All five systems remain in the primary comparison.

Consequently, the observed transfer advantage over the ordinary MLP is
robust to the tested optimization configurations, whereas superiority
over the wrapped MLP is not conclusively established. The expanded
optimization study concerns cross-system prediction and does not repeat
the ten within-system splits. Moreover, the four sensitivity
configurations reuse the same outer systems and should not be
interpreted as independent experimental replications.

\begin{figure}[!t]
\centering
\includegraphics[width=0.96\textwidth]{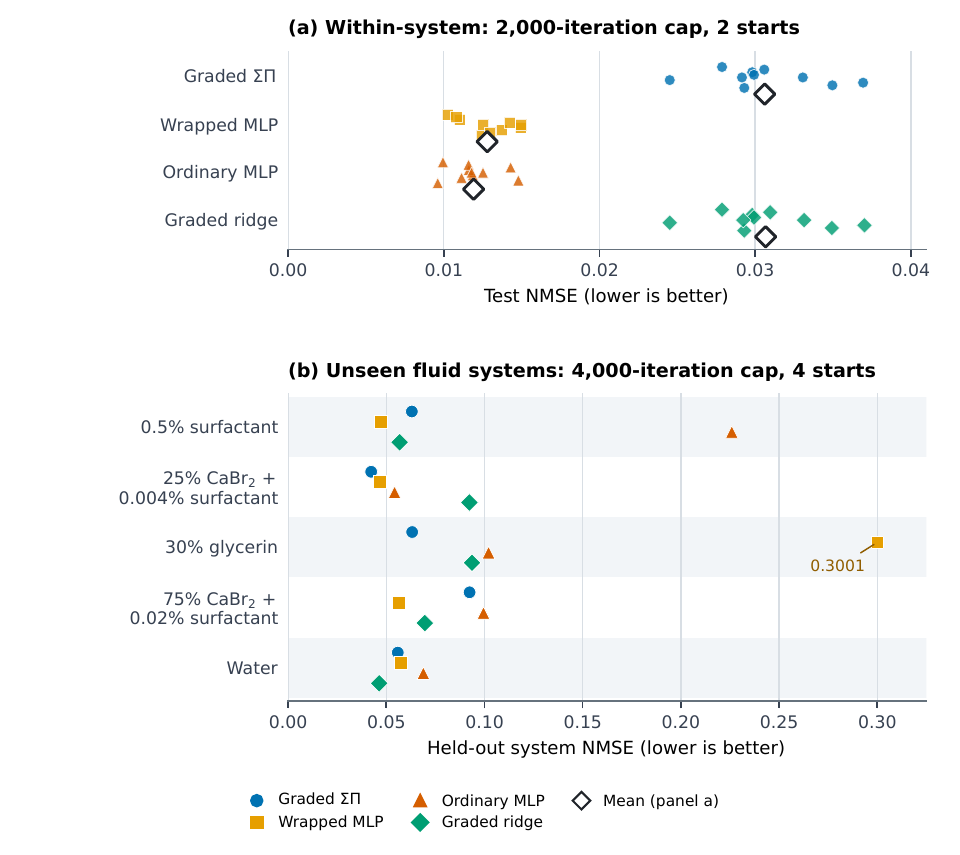}
\caption{Within-system prediction and cross-system generalization on
experimental pressure-drop data. Panel (a) presents test NMSE across
ten paired splits, with open diamonds indicating arithmetic means.
Panel (b) presents system-wise NMSE under the expanded optimization
configuration. The panels use different optimization budgets and
horizontal scales.}
\label{fig:pressuretransfer}
\end{figure}

Figure~\ref{fig:pressuretransfer} displays the individual split and
system errors underlying these comparisons.

\clearpage

\paragraph{Dilation and scope.}
At the original optimization budget, the fitted predictors are evaluated
on the same held-out observations under the transformation
$(x,y)\mapsto(\delta_t x,t^3y)$, for $t\in\{1/2,1,2,4\}$, with
normalization constants held fixed. The graded Sigma--Pi layer, graded
polynomial ridge regression, and scaling-aware wrapped MLP preserve
their respective NMSEs to numerical precision, with a maximum relative
homogeneity error of $2.35\times10^{-16}$ across the two evaluation
regimes. For the ordinary MLP, the mean NMSEs at $t=1/2,2,4$ are 2.7002,
0.6979, and 0.9818 within systems, and 7.5919, 0.7134, and 0.9714 across
systems. These transformations verify the implemented weighted
homogeneity of the predictors rather than provide independent physical
measurements or establish exact homogeneity of the underlying physical
process.

The measured-data experiment provides preliminary evidence of an
interpolation--transfer trade-off. The graded polynomial restriction
reduces predictive flexibility within known systems but yields
consistently lower cross-system error than the parameter-matched
ordinary MLP under the tested optimization configurations. However,
comparisons with the scaling-aware wrapped MLP and graded ridge
regression do not conclusively isolate the contributions of polynomial
structure and factorization.

The experimental scope is limited to five distinct fluid-property
combinations within a fixed pipe geometry. Omitted physical variables,
changes in flow regimes, and violations of the assumed grading may limit
applicability to other experimental conditions. The grouped validation
folds share development observations, and the optimization sensitivity
configurations do not constitute independent external replications.

Furthermore, the cubic terms in Equation~\eqref{eq:pressurelayer} place
the pressure-drop architecture outside the direct scope of
Theorem~\ref{thm:sharpcomparison}, whose sharp approximation guarantee
concerns real quadratic layers in the squared matrix Frobenius norm. The
observed transfer advantage is therefore an empirical finding rather
than a consequence of the quadratic approximation theorem. The
code, archived model predictions without observed targets, aggregate
results, and reproducibility instructions for the measured-data experiments
are publicly available at
\url{https://github.com/Ubaidafatima/Graded-SigmaPi-Pressure-Drop-Public}.
The version~1.0.0 software release is archived on Zenodo
(\href{https://doi.org/10.5281/zenodo.25782770}{doi:10.5281/zenodo.25782770})
under the MIT License for the original research software.
The original supplementary workbook can be obtained from
\cite{aldogaildata2021} and is not redistributed; the archived
prediction files omit the observed pressure values.

\section{Concluding remarks}\label{sec:discussion}

The graded neural-network and graded-transformer architectures
introduced in \cite{sh-89,sh-95} provide the
structural setting for these results. For their real quadratic
Sigma--Pi interaction layers, exact product width is unchanged by
grade compatibility, and optimal width-constrained approximation
has an explicit spectral allocation. The sharp bound
$E_R^{\mathrm{free}}\leq E_R^{\mathrm{gr}}\leq2E_R^{\mathrm{free}}$
quantifies the possible cost of preserving the grading during
compression. Matching midpoint sign spectra remove that cost
at every width. The coupling of positive and negative spectral
choices across complementary grades explains both conclusions.

The fuller architectural analysis connects this coefficient result
to continuous, dilation- and permutation-equivariant transformer
blocks, with an explicit residual-compression bound. For arbitrary
order, multiplicative pruning and propagation through a stack
control coordinate removal. Polynomial and radial approximation
specify the representational scope, while the fixed-feature
covering bound combines the pruning cost with estimation and
empirical optimization error. These results distinguish a compact
representation from a guarantee that its parameters can be learned.

The experiments make the same distinction. Correctly graded
coefficient spaces improve estimation on the tested algebraic
tasks, and a scaling wrapper gives an ordinary neural model the
same exact dilation consistency without closing the observed
estimation gap. Direct graded coefficient estimation nevertheless
remains competitive on the small tasks. As bilinear dimension
grows, fitting a correct low-rank model improves prediction with
fewer stored coefficients than dense graded regression; truncating
the fitted dense matrix does not recover the same accuracy at
the tested sample sizes. Incorrect-grade and full-rank controls
reverse these benefits. Compression of fitted and prescribed
quadratics further shows that coefficient-optimal and prediction-
optimal choices need not agree, as the fourth-moment formula explains.
The pressure-drop experiment extends the empirical evaluation to
measured physical data. Although the graded Sigma--Pi layer has larger
within-system prediction error than the neural baselines, it
consistently achieves smaller errors than the ordinary MLP across all
five held-out fluid systems. Under the expanded optimization
configuration, its mean cross-system NMSE is reduced by 42.45\% and
37.63\% relative to the ordinary and scaling-aware MLPs, respectively.
However, the comparison with the latter is sensitive to the glycerin
system, while the graded ridge comparison does not conclusively isolate
the benefit of factorization. These findings suggest that physically
motivated grading can provide a useful structural prior for cross-system
transfer, subject to the validity of the assumed grading, model
representation and experimental conditions. This empirical observation
lies beyond the direct scope of the sharp quadratic approximation
theorem.

The sharp approximation theorem concerns ordinary degree two over
$\R$ in a specified matrix Frobenius norm. Shared-factor multioutput
optimization and higher-degree Chow decomposition are not solved
by the independent quadratic allocations. The statistical bound
controls a fixed-feature head, not joint training of the backbone;
the experimental comparisons remain conditional on their targets,
priors, and optimization budgets. Higher-degree approximation,
common factors across outputs, distribution-dependent compression,
and evaluation of complete graded transformers remain directions
for further work.

\end{document}